\documentclass[letterpaper]{article}
\usepackage{aaai2027} 
\usepackage[hyphens]{url}  
\usepackage{graphicx} 
\usepackage{natbib}  
\usepackage{caption} 
\usepackage{algorithm}
\usepackage{algorithmic}

\usepackage{xspace}
\usepackage{multirow}
\usepackage{amsmath}
\usepackage{pifont}
\usepackage{amssymb}
\usepackage{newfloat}
\usepackage{listings}
\DeclareCaptionStyle{ruled}{labelfont=normalfont,labelsep=colon,strut=off} % DO NOT CHANGE THIS
\floatstyle{ruled}
\newfloat{listing}{tb}{lst}{}
\floatname{listing}{Listing}

\usepackage{booktabs}
\newcommand{\method}{GeoSurprise\xspace}
\newcommand{\ks}{CCSR\xspace}
\newcommand{\best}[1]{\textbf{#1}}
\newcommand{\second}[1]{\underline{#1}}

\newcommand{\supp}{\textit{Appendix}}
\title{GeoSurprise: Geometry-Aware Spatial Surprise Diffusion for Low-Altitude Remote Sensing Shadow Removal}
\author{
    Yuqian Meng\textsuperscript{\rm 1}, Ding Yuan\textsuperscript{\rm 1}, Yangyan Deng\textsuperscript{\rm 1}, Yifan Yang\textsuperscript{\rm 1}, Jiaxu Wan\textsuperscript{\rm 2}\corresponding
}
\affiliations{
    \textsuperscript{\rm 1}Beihang University, China \\
    \textsuperscript{\rm 2}Tianmushan Laboratory, China\\
    \{myqian, dyuan, dengyangyan, stephenyoung, wanjiaxu\}@buaa.edu.cn
}

\begin{document}

\maketitle

\begin{abstract}
Cast shadows in low-altitude remote sensing (LARS) imagery obscure surface appearance and hinder downstream visual understanding. Existing LARS shadow-removal methods face three major challenges: (1) scarcity of real paired datasets; (2) ambiguity between dark non-shadow and cast-shadow regions across diverse urban land-cover types; (3) high-resolution inference constrained by model input size, with detail loss from downsampling or illumination inconsistency from tiling. To address these issues, we make three contributions: (1) \ks, a large real-world urban LARS shadow-removal dataset comprising over 11K aligned shadow/shadow-free pairs, evaluation images at 2K+/4K+ resolutions, and 4.44~km$^2$ of ground coverage; (2) \method, a diffusion framework that models cast shadows as anomalous illumination attenuation within locally geometry-consistent surface neighborhoods and introduces geometry-aware spatial surprise (SpS) to measure this anomaly, thereby providing explicit spatial guidance for restoration and reducing over-correction of intrinsically dark regions; and (3) a hierarchical fusion strategy in Lab space for full-resolution restoration, providing multi-scale neighborhood context for SpS estimation and recursively fusing global references with local restorations to preserve illumination consistency and detail fidelity. Experiments on UAV-SC and \ks show that \method outperforms representative competing methods while supporting reliable restoration on high-resolution LARS imagery.
\end{abstract}

\begin{links}
    \link{Project}{https://github.com/myqian02/GeoSurprise/}
\end{links}

\section{Introduction}

Low-altitude remote-sensing (LARS) imagery has become increasingly important for geospatial applications~\citep{chi2024nefour, zhang2026mgfnet}. However, cast shadows are prevalent in urban LARS imagery and often disrupt illumination consistency and alter local photometric patterns across land-cover surfaces, degrading downstream tasks such as object recognition~\citep{wang2004shadow, wan2026online, wan2026eaglevision}, semantic segmentation~\citep{he2017mask, li2024object}, and geometric reconstruction~\citep{wan2025sp, zhang2025geometry}. Existing shadow removal methods have made substantial progress in both natural and LARS imagery. Natural-image methods mainly rely on appearance cues and contextual correlations between shadow and non-shadow regions~\cite{guo2023shadowformer, guo2023shadowdiffusion, yuan2026spw}, while LARS-oriented methods incorporate radiometric correction or illumination priors to accommodate aerial imaging variations~\cite{chi2025rsmamba, chi2025srdiffusion}.

\begin{figure*}[t]
    \centering
    \includegraphics[width=1.0\textwidth]{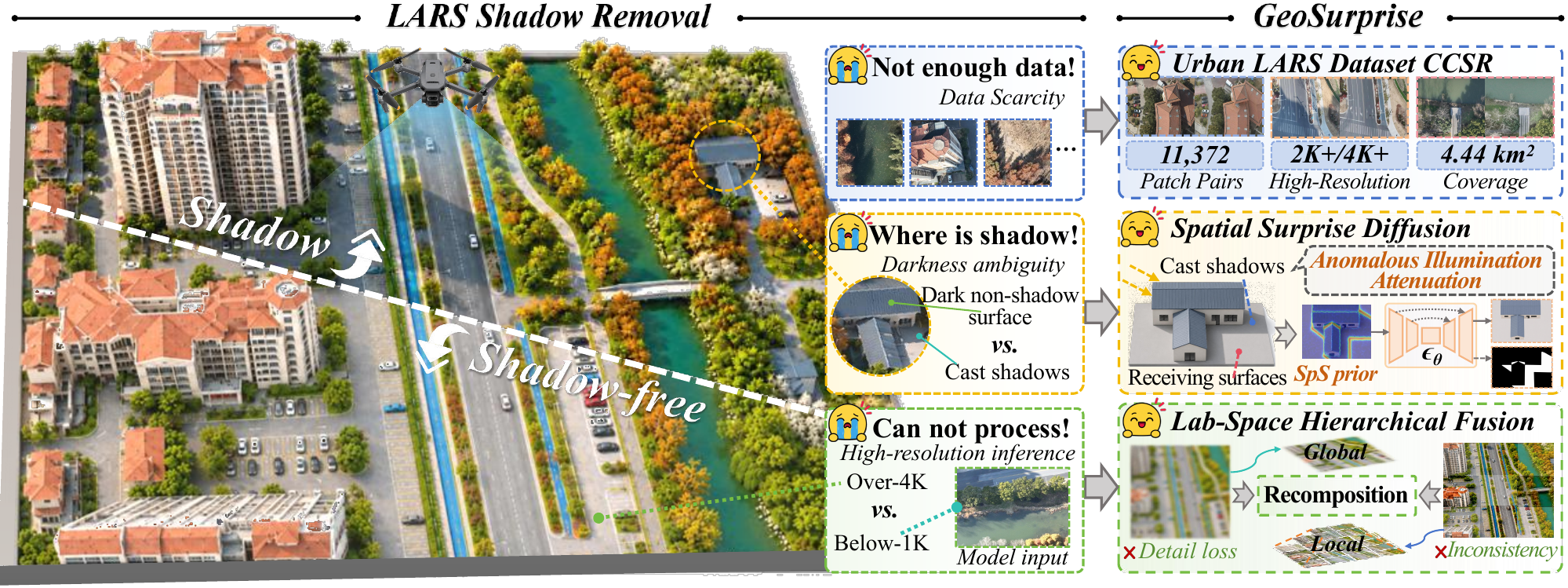}
    \caption{{Overview of GeoSurprise}. Existing LARS shadow-removal methods face three challenges: data scarcity, darkness ambiguity, and high-resolution inference. We address them via (1) \emph{\ks}, a real-world paired LARS shadow-removal dataset; (2) \emph{Spatial Surprise Diffusion}, which derives a geometry-aware SpS prior to provide explicit guidance for shadow removal; and (3) \emph{Lab-Space Hierarchical Fusion}, which reconciles global correction with local refinement for high-resolution inference.}
    \label{fig:teaser}
\end{figure*}

Despite recent progress, LARS shadow removal still faces three major challenges: \textbf{data scarcity, darkness ambiguity, and high-resolution inference}. First, the \textbf{data scarcity} of real paired LARS datasets restricts the practical applicability of existing models across various land-cover types, spatial resolutions, and shadow patterns~\citep{luo2023escnet}. Second, \textbf{darkness ambiguity} arises when intrinsic appearance differences among land-cover regions at various depths and elevations resemble the photometric variations caused by cast shadows, leading to over-correction of dark non-shadow regions. This ambiguity is particularly pronounced in urban LARS imagery, where aerial projection maps various surfaces at different depths onto a common image plane. Finally, the \textbf{high resolution} of LARS imagery makes it difficult to process the full image in a single pass, whereas conventional downsampling and tiling may compromise local detail fidelity and global illumination consistency, respectively.

To address these challenges, we propose \method, a geometry-aware spatial surprise diffusion framework for LARS shadow removal, and construct the CrabCity Shadow Removal Dataset (CCSR), a large real-world paired shadow removal dataset for urban LARS imagery. (1) \textbf{For data scarcity}, CCSR comprises over 11K aligned patch pairs, provides high-resolution evaluation images at over-2K and over-4K resolutions, and spans 4.44~km$^2$ of urban areas, allowing supervised training and high-resolution evaluation in real-world LARS scenarios. (2) \textbf{For darkness ambiguity}, \method exploits the geometric-photometric characteristics of cast-shadow formation. When elevated objects occlude direct sunlight, they induce abrupt luminance attenuation on receiving surfaces such as roads, rooftops, and lawns~\citep{zhao2025shadow}, while the underlying depth and normal generally remain locally consistent~\citep{guo2011single}. This inconsistency makes anomalous illumination attenuation within locally geometry-consistent neighborhoods a useful cue for shadow localization. Inspired by this phenomenon, we introduce \emph{spatial surprise}~(SpS), an explicit geometry-aware prior that measures neighborhood-relative luminance anomalies under local depth and normal consistency. SpS is further combined with semantic cues to condition diffusion-based restoration and auxiliary shadow localization for spatially focused correction. (3) \textbf{For high-resolution inference}, \method introduces Lab-space hierarchical fusion (Lab-HF), which provides multi-scale neighborhood context for robust SpS estimation and recursively integrates global references with local restorations to preserve illumination consistency and detail fidelity.

Our main contributions are summarized as follows.
\begin{itemize}
\item We construct \ks, a large real-world urban LARS shadow-removal dataset covering 4.44~km$^2$, with over 11K aligned pairs and evaluation at 2K+/4K+ resolutions.
\item We introduce \method, a geometry-aware diffusion framework that leverages SpS derived from anomalous illumination attenuation on locally geometry-consistent surfaces to provide explicit guidance for shadow removal.
\item We propose Lab-HF, supporting multi-scale neighborhoods for SpS estimation and progressively fusing global reference with local details for high-resolution inference.
\item Experiments on UAV-SC and \ks show that \method outperforms competing methods while supporting reliable restoration on high-resolution LARS imagery.
\end{itemize}

\begin{figure*}[t]
    \centering
    \includegraphics[width=0.98\textwidth]{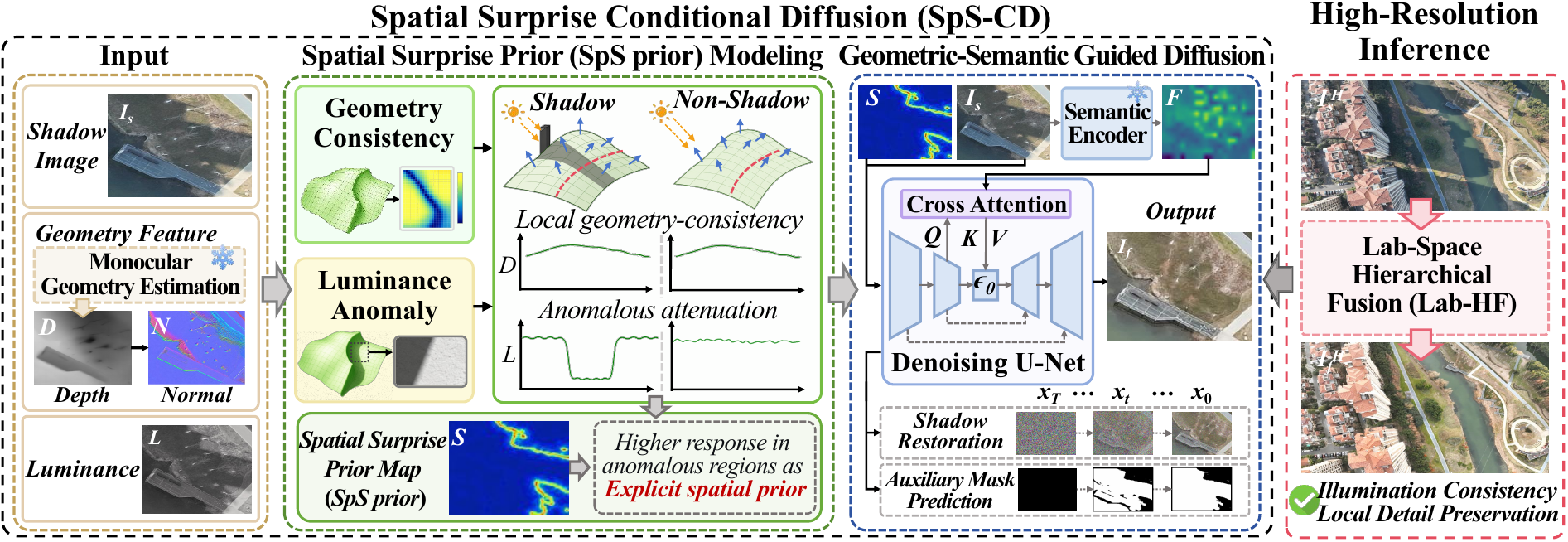}
    \caption{Framework of \method. The method constructs a SpS prior by modeling local geometry consistency and luminance anomaly, and integrates it with semantic cues to condition the diffusion model. A Lab-space hierarchical fusion strategy is introduced for high-resolution inference to reconcile global illumination consistency with local detail preservation.}
    \label{fig:framework}
\end{figure*}

\section{Related Work}
\subsection{Shadow Removal Methods}
Shadow removal has been extensively studied in natural images, ranging from Retinex-based decomposition~\cite{land1971retinex} and region-based reasoning to CNN-~\cite{chen2021canet}, Transformer-~\citep{guo2023shadowformer, yuan2026end} and diffusion-based restoration~\citep{guo2023shadowdiffusion}. For LARS imagery, existing methods further explore radiometric correction~\citep{luo2023escnet}, frequency-domain reconstruction~\citep{chi2024nefour}, physical priors~\citep{zhang2025geometry}, and cross-modal aggregation~\citep{chi2025crossmodal}. Nevertheless, many methods remain largely driven by appearance, texture, or learned degradation priors~\citep{jin2021dcshadow}, making cast shadows easily confused with dark non-shadow regions. This ambiguity is amplified in LARS imagery, where diverse surfaces with varying depths and appearances are projected onto a common image plane. Recent natural-image methods directly inject geometric cues into restoration networks as implicit priors~\citep{xu2025omnisr,lee2026phasr}. In contrast, \method explicitly constructs SpS by quantifying anomalous illumination attenuation within locally geometry-consistent neighborhoods, providing physically grounded and interpretable guidance to mitigate darkness ambiguity.

\subsection{Shadow Removal Datasets}
High-quality paired data are essential for supervised shadow removal. Natural-image datasets such as SRD~\cite{qu2017deshadownet}, ISTD~\cite{wang2018stacked}, and ISTD+~\cite{le2019shadow} are standard benchmarks for ground-level scenes, but they differ from LARS imagery in viewpoint, land-cover composition, shadow scale, and spatial resolution~\cite{guo2012paired, inoue2020learning, zhu2025real}. UAV-SC provides a valuable real-world LARS benchmark~\cite{luo2023escnet}, yet remains limited in scene diversity and scale variation. To fill this gap, \ks is constructed from carefully refined multi-temporal acquisitions, providing abundant and diverse paired samples.

\section{CrabCity Shadow Removal Dataset (\ks)}

\begin{table}[t]
    \centering
    \begin{tabular*}{\linewidth}{@{\extracolsep{\fill}}lccc@{}}
    \toprule
    Dataset & LARS & Train--P--H pairs & Max test res. \\
    \midrule
    ISTD/ISTD+ & \ding{55} & 1,330--540--N/A &  640$\times$480 \\
    SRD & \ding{55} & 2,680--408--N/A & 840$\times$640 \\
    UAV-SC & \ding{51} & 5,771--N/A--30 & 2048$\times$2048 \\
    \ks(Ours) & \ding{51} & \textbf{10,215--1,157--74 } & \textbf{4140$\times$2719} \\

    \bottomrule
    \end{tabular*}
    \caption{Comparison of real shadow-removal datasets. P/H: Patch-level/High-resolution test sets; N/A: Not Available.}
    \label{tab:dataset_comparison}
\end{table}

Real paired LARS shadow-removal datasets remain limited in scene diversity, spatial resolution, and land-cover coverage~\cite{barisic2022sim2air,le2019shadow}. To address this \textbf{data scarcity}, we construct \textbf{\ks} from over 1,000 source pairs across five urban scenes (covering representative elements such as buildings, vegetation, and water bodies). Through repeated aerial acquisitions, shadow images are captured under direct sunlight and shadow-free references under diffuse or weak direct illumination. A refinement pipeline then aligns references to shadow images with RoMa~\cite{edstedt2024roma}, applies reference-only radiometric correction, and resolves content discrepancies. Overall, 98.7\% of pairs achieve a mean alignment error $\le 1$~px. Further details are provided in our \supp.

To guarantee source-disjoint splits, we hold out about 10\% of source pairs per scene prior to cropping, yielding both the patch-level (CCSR-P) and 74 screened high-resolution test pairs (CCSR-H). Table~\ref{tab:dataset_comparison} compares \ks with existing real paired benchmarks, where ISTD and SRD contain ground-level imagery while UAV-SC and \ks target LARS scenes. Compared with UAV-SC, \ks enlarges the training set by 77.0\%, provides roughly $2.5\times$ as many high-resolution test pairs in CCSR-H (vs.\ 30 in UAV-SC), and reaches $2.7\times$ as many pixels in its largest test image. These extensions substantially broaden benchmark scale and evaluation scope. 

\section{Methodology}

\begin{figure*}[t]
    \centering
    \includegraphics[width=1.0\textwidth]{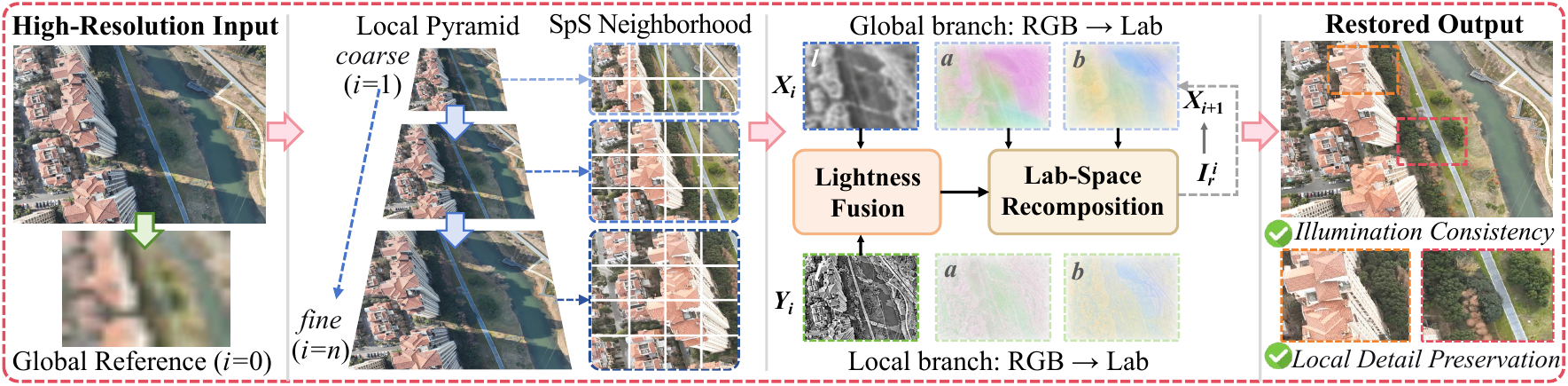}
    \caption{Framework of Lab-HF. For high-resolution inference, Lab-HF supports multi-scale SpS estimation and recursively fuses global references with local restoration pyramid in Lab space to achieve illumination consistency and detail preservation.}
    \label{fig:high-framework}
\end{figure*}

\subsection{Overall Architecture}

Shadow removal in low-altitude remote sensing (LARS) imagery primarily faces two algorithmic challenges: \textbf{darkness ambiguity} and \textbf{high-resolution inference}. For darkness ambiguity, the two-dimensional projection maps surfaces with different depths and appearances onto the same image plane, making intrinsic darkness readily confused with shadow-induced luminance attenuation. To address this issue, we construct a \textbf{spatial surprise (SpS) prior} to quantify anomalous luminance attenuation within locally geometry-consistent neighborhoods and use it as an explicit spatial condition, together with semantic cues, to guide diffusion-based restoration. For high-resolution inference, direct full-image processing is constrained by model input limits, while downsampling and tiling, respectively, lead to detail loss and global illumination inconsistency. We therefore propose \textbf{Lab-Space Hierarchical Fusion (Lab-HF)}, which integrates global correction with local refinement in a coarse-to-fine manner to preserve illumination consistency and detail fidelity.

Figure~\ref{fig:framework} presents the details of \method, comprising Spatial Surprise Conditional Diffusion (SpS-CD) for patch-level restoration and Lab-Space Hierarchical Fusion (Lab-HF) for high-resolution inference. Given $I_s$, SpS-CD estimates monocular depth $D$ and surface normals $N$ to characterize geometric consistency, then measures neighborhood-relative luminance anomalies to construct $S$. The SpS prior $S$ and semantic cues $F$ subsequently condition the diffusion model to recover the shadow-free image $I_f$ and predict an auxiliary shadow mask $M$. For high-resolution $I_s^H$, Lab-HF restores a downsampled whole-scene image as a global reference, builds a coarse-to-fine pyramid for multi-scale SpS estimation, and recursively fuses global references with local restorations in Lab space, yielding $I_f^H$ with illumination consistency and detail fidelity.

\subsection{Spatial Surprise Prior (SpS Prior) Modeling}

Aerial projection in LARS imagery juxtaposes regions with diverse geometry and appearance, exacerbating ambiguity between cast shadows and intrinsic darkness. Cast shadows introduce abrupt luminance attenuation without altering surface geometry, whereas appearance changes across different surfaces are often accompanied by geometric discontinuities. Accordingly, \method uses the SpS prior to measure neighborhood-relative local luminance deviations while suppressing responses at geometric discontinuities.

Given a shadow image $I_s$, \method estimates monocular depth $D$ and surface normals $N$. Let $\widetilde D$ and $\widehat N$ denote the standardized depth and consistently oriented unit normals, respectively. We estimate a normal-guided local depth slope $\mathbf g_N(p)$, with details provided in our \supp. For a pixel $q$ in the neighborhood $\Omega(p)$, define
\begin{equation}
\begin{aligned}
e_D(p,q)&=\left|\widetilde D(q)-\widetilde D(p)
-\mathbf g_N(p)^\top(\mathbf u(q)-\mathbf u(p))\right|,\\
e_N(p,q)&=\|\widehat N(p)-\widehat N(q)\|_2.
\end{aligned}
\end{equation}
where $\mathbf u$ denotes normalized image coordinates. The local geometric consistency weight $C_g$ is 
\begin{equation}
\begin{aligned}
G_\xi^2(p)&=
\left\langle e_\xi^2(p,q)\right\rangle_{q\in\Omega(p)},
\quad \xi\in\{D,N\},\\
C_g(p)&=\exp\left[-\left(
\frac{G_D^2(p)}{2\sigma_D^2}
+\frac{G_N^2(p)}{2\sigma_N^2}
\right)\right].
\end{aligned}
\end{equation}
where $\langle\cdot\rangle$ denotes the weighted local averaging and $\sigma_\xi=\max(\langle G_\xi\rangle_p,\varepsilon)$. This compensation reduces responses to planar slopes while retaining geometric and monocular-depth residuals. Then, pairwise compatibility $Z_g$ is enforced by
\begin{equation}
\begin{aligned}
\delta_D(p,q)&=\frac{e_D(p,q)+e_D(q,p)}{2},
\quad \delta_N(p,q)=e_N(p,q),\\
Z_g(p,q)&=
\mathbf 1[\delta_D(p,q)\leq\tau_D]\,
\mathbf 1[\delta_N(p,q)\leq\tau_N].
\end{aligned}
\end{equation}
Thus, only neighbors satisfying both thresholds ($\tau_D$ and $\tau_N$) contribute. In the log-luminance domain~\cite{land1971retinex}, let
$L(p)=\log(\operatorname{luma}(I_s(p))+\epsilon)$. The screened local reference $\bar L$ and attenuation anomaly $R$ are
\begin{equation}\label{eq:logluma-mean}
\bar L(p)=
\frac{\sum_{q\in\Omega(p)}K(p,q)Z_g(p,q)C_g(q)L(q)}
{\sum_{q\in\Omega(p)}K(p,q)Z_g(p,q)C_g(q)+\varepsilon},
\end{equation}
\begin{equation}\label{eq:atten-residual}
R(p)=[\bar L(p)-L(p)]_+.
\end{equation}
\noindent where $K(p,q)$ is a spatial kernel. In particular, if there are no valid neighbors of $p$, $R(p)$ is set to 0. The final SpS $S$ is 
\begin{equation}
S(p)=C_g(p)\left(1-\exp\left(-\frac{R(p)}{\sigma_L}\right)\right).
\end{equation}
where $\sigma_L=\max(\langle R\rangle_p,\varepsilon)$. Thus, $S$ measures anomalous attenuation over geometry-consistent neighborhoods while suppressing geometric-discontinuity responses.

\subsection{Geometric-Semantic Guided Diffusion}
Although the SpS prior highlights potential shadow-induced attenuation, its local geometry–luminance formulation may remain sensitive to material-driven appearance variations on geometry-consistent surfaces within the same plane. SpS-CD therefore combines the SpS prior $S$ with semantic cues $F$: the former provides explicit spatial guidance, while the latter provides high-level semantic context for coherent appearance recovery. Conditioned on both, SpS-CD iteratively restores the shadow-free image~\citep{ho2020ddpm} while jointly predicting an auxiliary shadow mask.

Let $x_0=I_f$ denote the shadow-free target. The forward diffusion process is defined as:
\begin{equation}
 x_t=\sqrt{\bar{\alpha}_t}x_0+\sqrt{1-\bar{\alpha}_t}\epsilon, \quad \epsilon\sim\mathcal{N}(0, \rm{I}).
\end{equation}
where $\bar{\alpha}_t$ denotes the cumulative noise schedule. The denoising U-Net predicts the added noise conditioned on the input $I_s$, the SpS prior $S$, and the semantic cues $F$:
\begin{equation}
\hat{\epsilon}_\theta=f_\theta(x_t,t,I_s,S,F).
\end{equation}
where $F$ is extracted by a frozen semantic encoder and injected into the U-Net bottleneck by cross-attention to preserve the high-level semantics of the scene.

Meanwhile, an auxiliary head predicts a soft shadow mask $\tilde M$ under pseudo-mask supervision, which is thresholded to obtain $M$ at inference. By sharing features with the restoration branch, this auxiliary task encourages shadow-sensitive representations and facilitates shadow-aware removal.

\begin{table*}[t]
    \centering
    \centering
    \begin{tabular*}{\linewidth}{@{\extracolsep{\fill}}lcccccccccc@{}}
    \toprule
    \multirow{2}{*}{Method} & \multirow{2}{*}{Venue} & \multicolumn{3}{c}{PSNR$\uparrow$} & \multicolumn{3}{c}{SSIM$\uparrow$} & \multicolumn{3}{c}{RMSE$\downarrow$} \\
    \cmidrule(lr){3-5}\cmidrule(lr){6-8}\cmidrule(lr){9-11}
     & & S & NS & All & S & NS & All & S & NS & All \\
    \midrule
    
    Input & - & 22.31 & 16.94 & 15.53 & 0.923 & 0.697 & 0.619 & 25.07 & 17.98 & 19.67 \\
    \midrule
    ShadowFormer~\cite{guo2023shadowformer} & AAAI & 32.71 & 24.37 & 23.44 & 0.971 & 0.880 & 0.835 & 9.67 & 9.29 & 9.59 \\
    DMTN~\cite{liu2023dmtn} & TMM & 31.61 & 24.16 & 23.03 & 0.966 & 0.870 & 0.820 & 11.52 & 9.93 & 10.26 \\
    TBRNet~\cite{liu2024tbrnet} & TNNLS & 31.23 & 23.66 & 22.58 & 0.962 & 0.831 & 0.772 & 11.41 & 10.84 & 10.95 \\
    ShadowDiffusion$^\dagger$~\cite{guo2023shadowdiffusion} & CVPR & 32.59 & 24.76 & 23.92 & \best{0.983} & 0.897 & 0.856 & 8.58 & 8.09 & 8.23 \\
    IFBlend$^\dagger$~\cite{vasluianu2024ifblend} & ECCV & 32.31 & 24.75 & 23.66 & \second{0.979} & 0.854 & 0.791 & 9.87 & 9.14 & 9.26 \\
    NeFour~\cite{chi2024nefour} & TGRS & 33.11 & 25.33 & 24.26 & 0.976 & 0.909 & 0.872 & 9.05 & 8.85 & 8.89 \\
    RSMamba~\cite{chi2025rsmamba} & TGRS & 33.21 & 25.48 & 24.42 & 0.977 & 0.910 & 0.875 & 9.11 & 8.95 & 9.00 \\
    SR-Diffusion~\cite{chi2025srdiffusion} & TGRS & 33.32 & \second{25.81} & \second{24.56} & \second{0.979} & \second{0.915} & \second{0.882} & 9.09 & 8.90 & 8.96 \\
    OmniSR$^\dagger$\cite{xu2025omnisr} & AAAI & \second{33.33} & 25.28 & 24.52 & 0.975 & 0.852 & 0.779 & 8.82 & 8.43 & 8.61 \\
    PhaSR$^\dagger$~\cite{lee2026phasr} & CVPR & 31.96 & 24.42 & 23.51 & 0.968 & 0.827 & 0.761 & \second{8.48} & \second{8.01} & \second{8.11} \\
    GeoSurprise (Ours) & - & \best{33.52} & \best{25.84} & \best{24.94} & \best{0.983} & \best{0.923} & \best{0.900} & \best{7.85} & \best{7.32} & \best{7.40} \\
    \bottomrule
    \end{tabular*}
    \caption{{Quantitative comparison on UAV-SC.} Best and second-best results are shown in bold and underlined. $^\dagger$ denotes results reproduced using the official code and split. S, NS, and All denote shadow, non-shadow, and full-image regions, respectively. }
    \label{tab:uavsc}
\end{table*}

\subsection{Lab-Space Hierarchical Fusion (Lab-HF)}
High-resolution LARS shadow removal requires both global illumination consistency and local detail fidelity. Direct full-resolution inference is limited by input-size constraints, whereas downsampling and tiling may respectively degrade fine structures and disrupt global illumination coherence. To reconcile this trade-off, Lab-HF recursively integrates multi-scale local predictions with coarse global guidance.

As shown in Figure~\ref{fig:high-framework}, given a high-resolution shadow image $I_s^H$, \method first restores a downsampled whole-scene pass to obtain $I_r^0$, which serves as the global illumination reference. A local pyramid $\{I_s^i\}_{i=1}^{n}$ is then constructed for coarse-to-fine restoration. At level $i$, $I_s^i$ is partitioned into fixed-size tiles, which are restored and stitched into a local prediction $Y_i$. As identical tiles cover different scene extents across resolutions, the pyramid provides multi-scale neighborhood support for SpS estimation, where coarser levels capture large-scale shadow patterns while finer levels retain local structure details. 

Since shadow removal primarily achieves illumination correction, cross-scale fusion is performed in the Lab color space, which approximately decouples lightness from chromaticity. At level $i$, the preceding result $I_r^{i-1}$ is upsampled as the global reference $X_i$. Let $(\ell_i^g,a_i^g,b_i^g)=T_{\mathrm{Lab}}(X_i)$ and $(\ell_i^y,a_i^y,b_i^y)=T_{\mathrm{Lab}}(Y_i)$. The fused result is computed as
\begin{equation}
I_r^i=T_{\mathrm{Lab}}^{-1}\left(\mathcal{G}_k(\ell_i^g)+\ell_i^y-\mathcal{G}_k(\ell_i^y),a_i^g,b_i^g\right).
\label{eq:lab_fusion}
\end{equation}
\noindent where $\mathcal{G}_k$ denotes a Gaussian low-pass filter. The fusion combines the low-frequency lightness and chromaticity of $X_i$ with the high-frequency lightness of $Y_i$, maintaining global illumination consistency while recovering fine luminance details. The result $I_r^i$ is recursively propagated as the global reference to the next level, yielding the final output $I_f^H=I_r^n$ with coherent illumination and reduced tiling artifacts. 

\begin{table}[t]
    \centering
    \setlength{\tabcolsep}{3pt}
    \centering
    \begin{tabular*}{\linewidth}{@{\extracolsep{\fill}}clccc@{}}
    \toprule
    & Method & PSNR$\uparrow$ & SSIM$\uparrow$ & RMSE$\downarrow$ \\
    \midrule
    \multirow{8}{*}{P} & Patch-level input & 15.74 & 0.615 & 19.33 \\
    & ShadowFormer (AAAI'23) & 22.79 & 0.834 & 9.51 \\
    & ShadowDiffusion (CVPR'23) & 23.04 & \second{0.858} & 8.65 \\
    & IFBlend (ECCV'24) & 23.39 & 0.807 & 8.52 \\
    & NeFour (TGRS'24) & 21.45 & 0.752 & 11.95 \\
    & OmniSR (AAAI'25) & \second{24.05} & 0.815 & 8.90 \\
    & PhaSR (CVPR'26) & 23.39 & 0.821 & \second{8.34} \\
    & GeoSurprise (Ours) & \best{24.19} & \best{0.878} & \best{7.57} \\
    \midrule
    \multirow{6}{*}{H} & High-resolution input & 15.95 & 0.634 & 18.60 \\
    & ShadowFormer (AAAI'23) & 19.04 & 0.727 & 14.42 \\
    & ShadowDiffusion (CVPR'23) & 19.21 & 0.704 & 12.31 \\
    & NeFour (TGRS'24)& 18.80 & 0.695 & 14.81 \\
    & OmniSR (AAAI'25) & \second{21.35} & \second{0.732} & \second{10.62} \\
    & GeoSurprise (Ours) & \best{21.77} & \best{0.740} & \best{10.39} \\
    \bottomrule
    \end{tabular*}
    \caption{{Quantitative comparison on \ks}. Best and second-best results are shown in bold and underlined. P and H denote \ks-P and \ks-H test sets, respectively. All methods are trained and evaluated on the same split using official code. Due to input-size limits, competing methods process high-resolution images as 256$\times$256 tiles and stitch the restoration.}
    \label{tab:ks}
\end{table}

\subsection{Loss Function}
The model is jointly optimized for diffusion noise estimation and auxiliary shadow-mask prediction. The diffusion branch minimizes the $L_1$ distance between the predicted noise $\hat{\epsilon}_{\theta}$ and the sampled noise $\epsilon$, while the mask branch predicts a soft shadow map $\tilde{M}$ supervised by a pseudo-mask $M^*$ generated from each shadow/shadow-free pair. Finally, the total loss is 
\begin{equation}
\mathcal{L}_{\mathrm{total}} = \left\|\hat{{\epsilon}}_{\theta}-{\epsilon}\right\|_1 + \lambda \cdot\left\|\tilde{M}-M^*\right\|_1.
\label{eq:loss}
\end{equation}
where $\lambda$ balances the two objectives and is set to $0.1$ following~\citep{wang2025softshadow, yu2023fsr}.

\begin{figure*}[t]
    \centering
    \includegraphics[width=\linewidth]{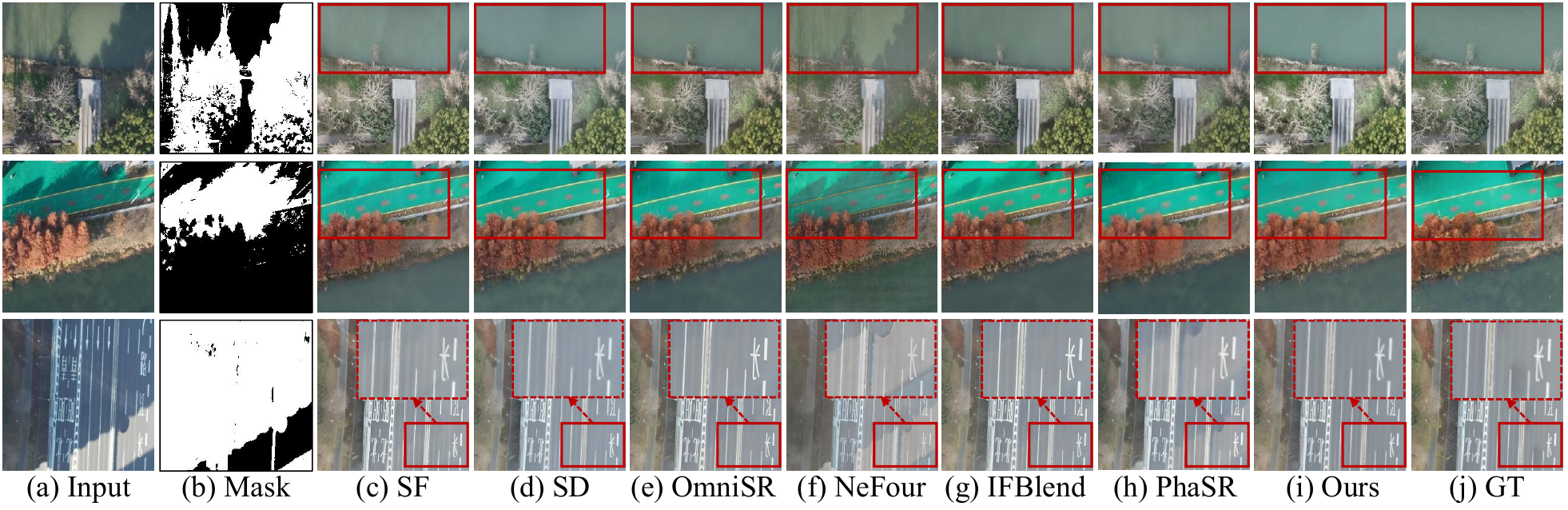}
    \caption{{Visualization on \ks-P.} Compared with ShadowFormer (\emph{SF})~\cite{guo2023shadowformer}, ShadowDiffusion (\emph{SD})~\cite{guo2023shadowdiffusion}, \emph{OmniSR}~\cite{xu2025omnisr}, \emph{NeFour}~\cite{chi2024nefour}, \emph{IFBlend}~\cite{vasluianu2024ifblend}, and \emph{PhaSR}~\cite{lee2026phasr}, our method achieves more faithful shadow-free restoration on diverse urban surfaces. \emph{Mask}: auxiliary mask predicted by our model.}
    \label{fig:ks_vis}
\end{figure*}

\begin{figure}[t]
    \centering
    \includegraphics[width=\linewidth]{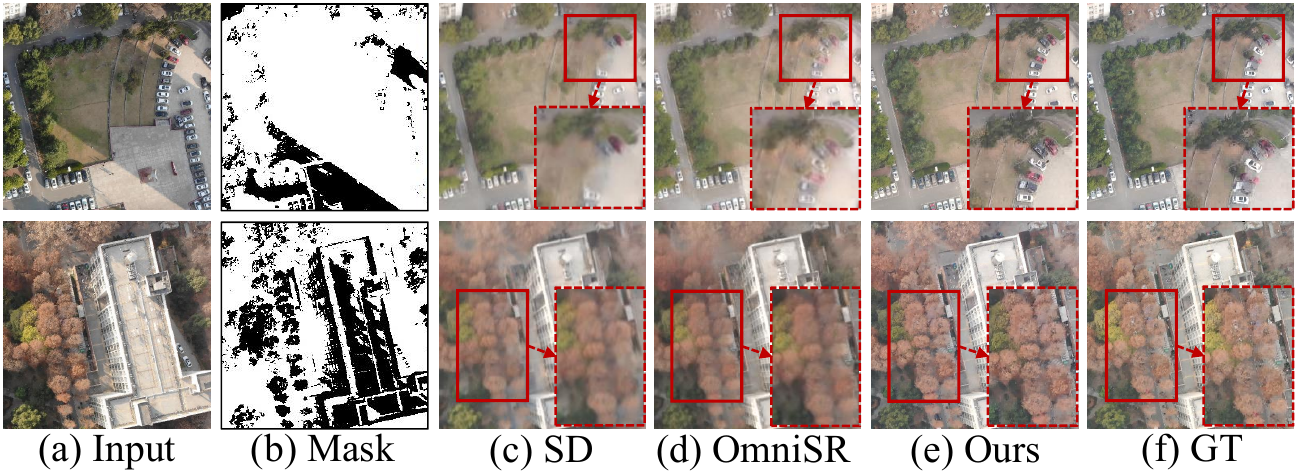}
    \caption{{Visualization on UAV-SC.} Our method produces well-localized masks and yields higher fidelity and fewer artifacts than competing methods.}
    \label{fig:uavsc_vis}
\end{figure}

\begin{figure}[t]
    \centering
    \includegraphics[width=\linewidth]{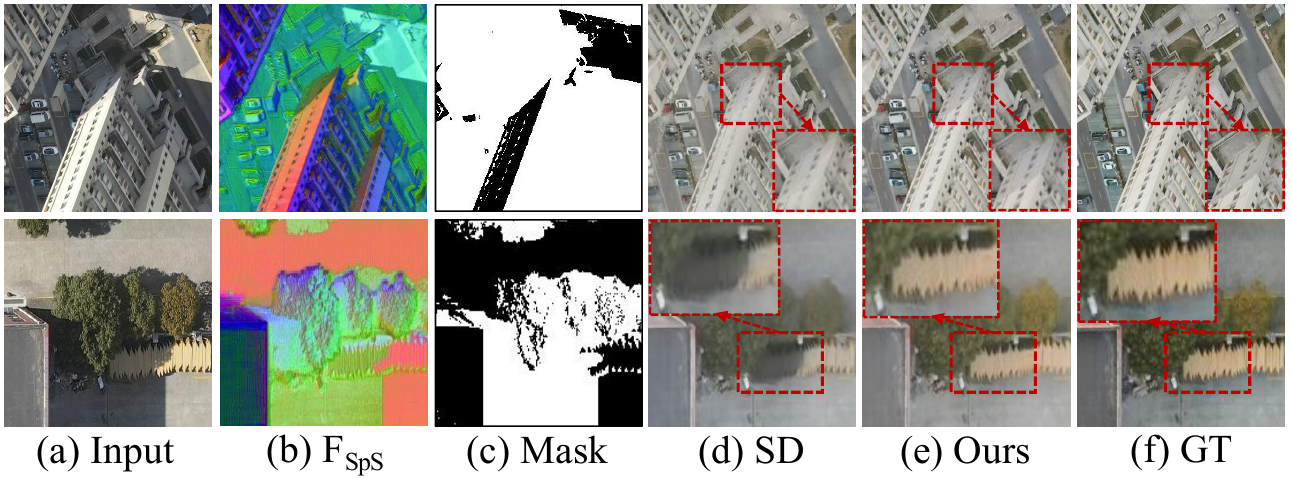}
    \caption{{Visualization under ambiguity between cast shadows and intrinsic darkness.} $F_{\mathrm{SpS}}$ visualizes SpS features via PCA (similar colors denote similar features), aiding shadow localization while preserving dark surfaces.}
    \label{fig:ambiguity}
\end{figure}

\section{Experiments}
\subsection{Experimental Settings}
\paragraph{Implementation Details.}
\method is implemented in PyTorch and trained on an NVIDIA RTX A5000 GPU for 1000 epochs using Adam~\cite{kingma2014adam} with learning rate $3\times10^{-5}$. We use a ShadowDiffusion-based U-Net backbone~\cite{guo2023shadowdiffusion} with 25 DDPM sampling steps~\cite{ho2020ddpm}. For SpS-CD, depth and semantic cues are extracted by pretrained Depth Anything 3~\cite{lin2025depthanything3} and frozen DINOv3~\cite{meta2025dinov3}. Lab-HF uses a three-level pyramid ($n=3$), and mask-based baselines follow the official mask-generation protocols.

\paragraph{Benchmark Datasets.}
We evaluate our method on the UAV-SC and \ks datasets. UAV-SC contains 5,801 LARS image pairs, following its official train/test split~\cite{luo2023escnet}. \ks provides 10,215 aligned shadow/shadow-free patch pairs for training. For evaluation, \ks-P provides 1,157 patch-level pairs, while \ks-H contains 74 high-resolution pairs, ranging from 2520$\times$1560 to 4140$\times$2719. 

\paragraph{Evaluation Metrics.}
Following existing shadow removal work~\cite{guo2023shadowdiffusion, guo2023shadowformer, xu2025detail}, we use PSNR, SSIM~\cite{wang2004image} and RMSE as evaluation metrics, where RMSE is computed in the Lab color space to measure luminance and chromaticity errors. Higher PSNR/SSIM and lower RMSE indicate better restoration performance. 

\subsection{Comparison with State-of-the-Art Methods}
We compare our method with representative natural-image and LARS approaches, including ShadowFormer~\cite{guo2023shadowformer}, DMTN~\cite{liu2023dmtn}, TBRNet~\cite{liu2024tbrnet}, ShadowDiffusion~\cite{guo2023shadowdiffusion}, IFBlend~\cite{vasluianu2024ifblend}, NeFour~\cite{chi2024nefour}, RSMamba~\cite{chi2025rsmamba}, SR-Diffusion~\cite{chi2025srdiffusion}, OmniSR~\cite{xu2025omnisr}, and PhaSR~\cite{lee2026phasr}.

\paragraph{Quantitative Analysis.}
Tables~\ref{tab:uavsc} and~\ref{tab:ks} show that \method achieves the best (or tied-best) performance across all full-image and region-specific metrics on both benchmarks without external shadow masks. On UAV-SC, compared with the strongest competitor SR-Diffusion, it improves full-image PSNR by $0.38$~dB and SSIM by $0.018$, while reducing RMSE by $17.4\%$, and surpasses the baseline ShadowDiffusion by $1.02$~dB in PSNR, $0.044$ in SSIM, and $10.1\%$ in RMSE. The consistent gains across shadow and non-shadow regions indicate effective shadow correction with limited distortion to unaffected content, while the non-shadow improvements further support the role of SpS in mitigating over-correction of intrinsically dark regions. On \ks, \method also achieves the best results under both patch-level and high-resolution evaluation settings, outperforming OmniSR in PSNR by $0.14$ and $0.42$~dB, respectively, with larger corresponding gains of $1.15$ and $2.56$~dB over ShadowDiffusion. These consistent improvements across datasets and evaluation scales support the effectiveness of SpS-guided restoration and Lab-HF for high-resolution LARS imagery.

\begin{table}[t]
    \centering
    \centering
    \begin{tabular*}{\linewidth}{@{\extracolsep{\fill}}@{} ccccc@{}}
    \toprule
     SpS prior & Strategy & PSNR$\uparrow$ & SSIM$\uparrow$ & RMSE$\downarrow$ \\
    \midrule
    \ding{55} & Downsampling & 18.47 & 0.493 & 13.40 \\
    \ding{55} & Tiling & 19.86 & 0.703 & 11.81 \\
    \ding{55} & Lab-HF & 20.33 & 0.717 & 11.58 \\ 
    \ding{51} & Downsampling & 18.79 & 0.498 & 13.15 \\ 
    \ding{51} & Tiling & 21.50 & 0.727 & 10.89 \\
    \ding{51} & Lab-HF & \best{21.77} & \best{0.740} & \best{10.39} \\
    \bottomrule
    \end{tabular*}
    \caption{{Ablation of the SpS prior and high-resolution inference strategies on \ks-H}.}
    \label{tab:ablation_diffusion}
\end{table}

\begin{table}[t]
    \centering
    \setlength{\tabcolsep}{5pt}
    \begin{tabular*}{\linewidth}{@{\extracolsep{\fill}}cccccc@{}}
    \toprule
    Lumin. & Depth & Normal & PSNR$\uparrow$ & SSIM$\uparrow$ & RMSE$\downarrow$ \\
    \midrule
    & & & 23.75 & 0.869 & 7.90 \\
    \ding{51} & & & 23.90 & 0.872 & 7.77 \\
    \ding{51} & \ding{51} & & 23.94 & 0.873 & 7.76 \\
    \ding{51} & & \ding{51} & 24.00 & 0.873 & 7.74 \\
    \ding{51} & \ding{51} & \ding{51} & \best{24.19} & \best{0.878} & \best{7.57} \\
    \bottomrule
    \end{tabular*}
    \caption{Ablation of the SpS prior components on \ks-P. The first row denotes our restoration model without SpS (Lumin.: luminance).}
    \label{tab:ablation_surprise}
\end{table}

\begin{figure}[t]
    \centering
    \includegraphics[width=1.0\linewidth]{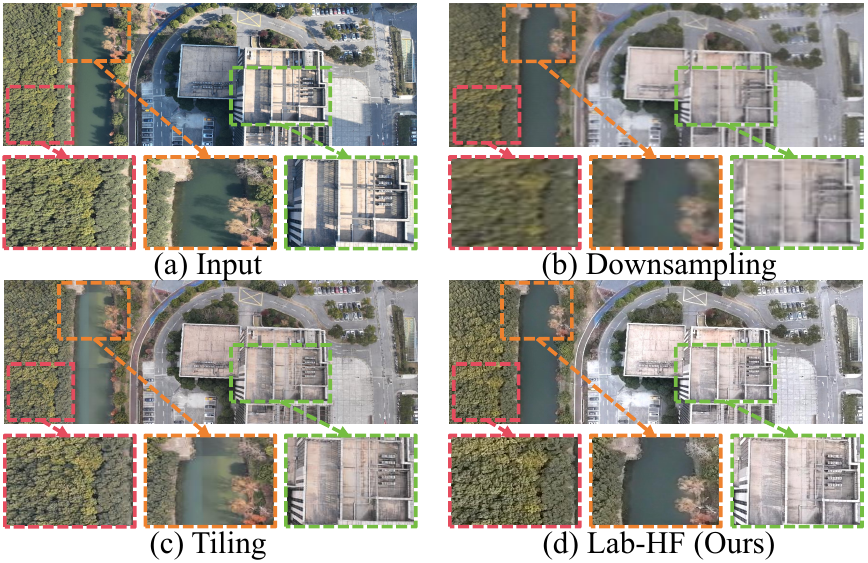}
    \caption{{Visualization of high-resolution inference.} Lab-HF better balances illumination consistency and detail fidelity.}
    \label{fig:high_resolution}
\end{figure}

\paragraph{Visualization.}
Figures~\ref{fig:ks_vis} and~\ref{fig:uavsc_vis} compare the restoration results on \ks-P and UAV-SC, respectively. Competing methods often leave residual shadows near shadow boundaries or introduce local color inconsistencies and structural distortions, whereas our method achieves consistent illumination recovery while preserving fine textures and surface appearance. The auxiliary predicted shadow masks also closely align with the shadow regions, indicating that the proposed SpS guidance helps localize shadow-related changes and enables focused correction of shadow-induced illumination attenuation. Figure~\ref{fig:ambiguity} further examines challenging scenes where intrinsically dark rooftops, buildings, and vegetation resemble cast shadows. The PCA visualization of the SpS feature $F_{\mathrm{SpS}}$ separates geometric surfaces while reflecting illumination contrast within consistent regions. Whereas ShadowDiffusion (SD) retains shadow residuals or over-corrects dark non-shadow regions, our method better distinguishes cast shadows from intrinsic darkness and preserves ambiguous surfaces, demonstrating the benefits of geometry-aware spatial guidance and semantic cues.

\subsection{Ablation Study}
We conduct ablation studies of SpS prior and Lab-HF on \ks, with additional analyses in our \supp.

\subsubsection{Effectiveness of SpS prior.}
As shown in Table~\ref{tab:ablation_diffusion}, incorporating the SpS prior yields consistent performance improvements across all evaluated inference strategies on \ks-H. These results indicate that, by explicitly encoding localized illumination attenuation anomalies, the SpS provides effective spatial guidance for shadow localization and restoration. Table~\ref{tab:ablation_surprise} further evaluates the luminance and geometric cues used in SpS construction. Using luminance anomalies improves restoration performance, indicating that shadow-induced illumination attenuation provides an informative cue for spatial guidance. Incorporating depth and normal cues leads to further improvements by constraining photometric comparisons within geometrically consistent neighborhoods, thereby enhancing the spatial selectivity of SpS and suppressing false responses to intrinsic darkness and structural discontinuities. Combining all cues yields the best performance, supporting their complementarity in SpS estimation.

\subsubsection{Effectiveness of Lab-HF.}
Table~\ref{tab:ablation_diffusion} compares three high-resolution inference strategies under the same $256\times256$ input constraint for SpS-CD. Tiling restores fixed-size tiles and stitches the results, whereas downsampling performs low-resolution restoration followed by super-resolution reconstruction~\citep{chen2023activating}. Lab-HF performs best with and without the SpS prior. With SpS, it surpasses downsampling and tiling by 2.98~dB and 0.27~dB in PSNR, respectively, suggesting that the two components are complementary. Although tiling remains quantitatively competitive by preserving local restoration quality, it may introduce cross-tile inconsistencies. As shown in Figure~\ref{fig:high_resolution}, tiling causes lightness discrepancies and visible seams, whereas downsampling oversmooths fine details. Leveraging multi-scale neighborhoods for SpS estimation and hierarchically fusing coarse references with fine restorations, Lab-HF enhances restoration quality while balancing global illumination consistency and local detail preservation in high-resolution LARS imagery.

\section{Conclusion}
This paper introduces \method, a geometry-aware spatial surprise diffusion framework for LARS shadow removal. By modeling cast shadows as anomalous illumination attenuation within locally geometry-consistent surface neighborhoods, \method constructs an SpS prior to measure such anomalies and provides explicit guidance for shadow-aware restoration. For high-resolution inference, Lab-HF recursively fuses coarse global references with multi-scale local restoration in Lab space, preserving both illumination consistency and fine details. We also construct CCSR, a large real-world urban LARS dataset with aligned shadow/shadow-free pairs across multiple scenes and resolutions. Experiments on UAV-SC and \ks demonstrate that \method achieves robust restoration across diverse LARS scenes.

\subsubsection{Limitations.}
\method may be less effective in fully shadowed scenes, where insufficient non-shadow references weaken the luminance contrast for reliable SpS estimation.

\section*{Acknowledgments}
This work was supported by National Natural Science Foundation of China (62433003, 62476017).

\bibliography{ref}

@inproceedings{lee2026phasr,
  title={PhaSR: Generalized Image Shadow Removal with Physically Aligned Priors},
  author={Lee, Chia-Ming and Lin, Yu-Fan and Hsiao, Yu-Jou and Jiang, Jin-Hui and Liu, Yu-Lun and Hsu, Chih-Chung},
  booktitle={Proceedings of the IEEE/CVF Conference on Computer Vision and Pattern Recognition},
  pages={22679--22688},
  year={2026}
}

@inproceedings{wang2004shadow,
  title={Shadow detection and removal for traffic images},
  author={Wang, Jung-Ming and Chung, YC and Chang, CL and Chen, Sei-Wang},
  booktitle={IEEE International Conference on Networking, Sensing and Control, 2004},
  volume={1},
  pages={649--654},
  year={2004},
  organization={IEEE}
}

@inproceedings{he2017mask,
  title={Mask r-cnn},
  author={He, Kaiming and Gkioxari, Georgia and Doll{\'a}r, Piotr and Girshick, Ross},
  booktitle={Proceedings of the IEEE international conference on computer vision},
  pages={2961--2969},
  year={2017}
}

@inproceedings{guo2011single,
  title={Single-image shadow detection and removal using paired regions},
  author={Guo, Ruiqi and Dai, Qieyun and Hoiem, Derek},
  booktitle={CVPR 2011},
  pages={2033--2040},
  year={2011},
  organization={IEEE}
}

@article{li2024object,
  title={Object segmentation-assisted inter prediction for versatile video coding},
  author={Li, Zhuoyuan and Yuan, Zikun and Li, Li and Liu, Dong and Tang, Xiaohu and Wu, Feng},
  journal={IEEE Transactions on Broadcasting},
  volume={70},
  number={4},
  pages={1236--1253},
  year={2024},
  publisher={IEEE}
}

@inproceedings{zhao2025shadow,
  title={Shadow generation using diffusion model with geometry prior},
  author={Zhao, Haonan and Liu, Qingyang and Tao, Xinhao and Niu, Li and Zhai, Guangtao},
  booktitle={Proceedings of the Computer Vision and Pattern Recognition Conference},
  pages={7603--7612},
  year={2025}
}

@article{land1971retinex,
  title={Lightness and retinex theory},
  author={Land, Edwin H and McCann, John J},
  journal={Journal of the Optical Society of America},
  volume={61},
  number={1},
  pages={1--11},
  year={1971},
  publisher={Optical Society of America}
}

@inproceedings{qu2017deshadownet,
  title={Deshadownet: A multi-context embedding deep network for shadow removal},
  author={Qu, Liangqiong and Tian, Jiandong and He, Shengfeng and Tang, Yandong and Lau, Rynson WH},
  booktitle={Proceedings of the IEEE conference on computer vision and pattern recognition},
  pages={4067--4075},
  year={2017}
}

@inproceedings{chen2021canet,
  title={Canet: A context-aware network for shadow removal},
  author={Chen, Zipei and Long, Chengjiang and Zhang, Ling and Xiao, Chunxia},
  booktitle={Proceedings of the IEEE/CVF international conference on computer vision},
  pages={4743--4752},
  year={2021}
}

@inproceedings{wang2018stacked,
  title={Stacked conditional generative adversarial networks for jointly learning shadow detection and shadow removal},
  author={Wang, Jifeng and Li, Xiang and Yang, Jian},
  booktitle={Proceedings of the IEEE conference on computer vision and pattern recognition},
  pages={1788--1797},
  year={2018}
}

@inproceedings{jin2021dcshadow,
  title={Dc-shadownet: Single-image hard and soft shadow removal using unsupervised domain-classifier guided network},
  author={Jin, Yeying and Sharma, Aashish and Tan, Robby T},
  booktitle={Proceedings of the IEEE/CVF international conference on computer vision},
  pages={5027--5036},
  year={2021}
}

@inproceedings{guo2023shadowformer,
  title={ShadowFormer: Global context helps shadow removal},
  author={Guo, Lanqing and Huang, Siyu and Liu, Ding and Cheng, Hao and Wen, Bihan},
  booktitle={Proceedings of the AAAI conference on artificial intelligence},
  volume={37},
  pages={710--718},
  year={2023}
}

@inproceedings{guo2023shadowdiffusion,
  title={Shadowdiffusion: When degradation prior meets diffusion model for shadow removal},
  author={Guo, Lanqing and Wang, Chong and Yang, Wenhan and Huang, Siyu and Wang, Yufei and Pfister, Hanspeter and Wen, Bihan},
  booktitle={Proceedings of the IEEE/CVF Conference on Computer Vision and Pattern Recognition},
  pages={14049--14058},
  year={2023}
}

@article{yuan2026spw,
  title={SPW-Net: An efficient soft prior-guided wavelet attention network for shadow removal},
  author={Yuan, Ding and Meng, Yuqian and Wan, Jiaxu and Deng, Yangyan and Zhang, Hong and Yuan, Xiaochen and Li, Xiying and Yang, Yifan},
  journal={Neurocomputing},
  volume={712},
  pages={135440},
  year={2026},
  publisher={Elsevier}
}

@inproceedings{xu2025omnisr,
  title={Omnisr: Shadow removal under direct and indirect lighting},
  author={Xu, Jiamin and Li, Zelong and Zheng, Yuxin and Huang, Chenyu and Gu, Renshu and Xu, Weiwei and Xu, Gang},
  booktitle={Proceedings of the AAAI Conference on Artificial Intelligence},
  volume={39},
  pages={8887--8895},
  year={2025}
}

@article{luo2023escnet,
  title={An evolutionary shadow correction network and a benchmark {UAV} dataset for remote sensing images},
  author={Luo, Shuang and Li, Huifang and Li, Yiqiu and Shao, Chenglin and Shen, Huanfeng and Zhang, Liangpei},
  journal={IEEE Transactions on Geoscience and Remote Sensing},
  volume={61},
  pages={1--14},
  year={2023},
  publisher={IEEE}
}

@article{chi2024nefour,
  title={Neural implicit Fourier transform for remote sensing shadow removal},
  author={Chi, Kaichen and Li, Junjie and Jing, Wei and Li, Qiang and Wang, Qi},
  journal={IEEE Transactions on Geoscience and Remote Sensing},
  volume={62},
  pages={1--10},
  year={2024},
  publisher={IEEE}
}

@article{chi2025rsmamba,
  title={RSMamba: Biologically plausible retinex-based mamba for remote sensing shadow removal},
  author={Chi, Kaichen and Guo, Sai and Chu, Jun and Li, Qiang and Wang, Qi},
  journal={IEEE Transactions on Geoscience and Remote Sensing},
  volume={63},
  pages={1--10},
  year={2025},
  publisher={IEEE}
}

@article{chi2025srdiffusion,
  title={A diffusion model with physically plausible gradient for remote sensing shadow removal},
  author={Chi, Kaichen and Li, Junjie and Chu, Jun and Li, Qiang and Wang, Qi},
  journal={IEEE Transactions on Geoscience and Remote Sensing},
  volume={63},
  pages={1--11},
  year={2025},
  publisher={IEEE}
}

@article{zhang2025geometry,
  title={Shadow detection and removal for remote sensing images via multi-feature adaptive optimization and geometry-aware illumination compensation},
  author={Zhang, Zhizheng and Cao, Rui and Sheng, Hongting and Guo, Mingqiang and Shao, Zhenfeng and Wu, Liang},
  journal={Expert Systems with Applications},
  volume={282},
  pages={127769},
  year={2025},
  publisher={Elsevier}
}

@article{chi2025crossmodal,
  title={Cross-modal spherical aggregation for weakly supervised remote sensing shadow removal},
  author={Chi, Kaichen and Jing, Wei and Li, Junjie and Li, Qiang and Wang, Qi},
  journal={IEEE Transactions on Multimedia},
  volume={28},
  pages={813--824},
  year={2025},
  publisher={IEEE}
}

@inproceedings{edstedt2024roma,
  title={Roma: Robust dense feature matching},
  author={Edstedt, Johan and Sun, Qiyu and B{\"o}kman, Georg and Wadenb{\"a}ck, M{\aa}rten and Felsberg, Michael},
  booktitle={Proceedings of the IEEE/CVF Conference on Computer Vision and Pattern Recognition},
  pages={19790--19800},
  year={2024}
}

@misc{lin2025depthanything3,
  title={Depth anything 3: Recovering the visual space from any views},
  author={Lin, Haotong and Chen, Sili and Liew, Junhao and Chen, Donny Y and Li, Zhenyu and Shi, Guang and Feng, Jiashi and Kang, Bingyi},
  year={2025},
  eprint = {2511.10647},
  archivePrefix = {arXiv}
}

@inproceedings{ho2020ddpm,
  title={Denoising diffusion probabilistic models},
  author={Ho, Jonathan and Jain, Ajay and Abbeel, Pieter},
  booktitle = {Advances in Neural Information Processing Systems},
  volume={33},
  pages={6840--6851},
  year={2020}
}

@misc{meta2025dinov3,
  title={Dinov3},
  author={Sim{\'e}oni, Oriane and Vo, Huy V and Seitzer, Maximilian and Baldassarre, Federico and Oquab, Maxime and Jose, Cijo and Khalidov, Vasil and Szafraniec, Marc and Yi, Seungeun and Ramamonjisoa, Micha{\"e}l and others},
  year={2025},
  eprint = {2508.10104},
  archivePrefix = {arXiv}
}

@misc{kingma2014adam,
  title         = {Adam: A Method for Stochastic Optimization},
  author        = {Kingma, Diederik P. and Ba, Jimmy},
  year          = {2014},
  eprint        = {1412.6980},
  archivePrefix = {arXiv},
}

@article{liu2024tbrnet,
  title={A shadow imaging bilinear model and three-branch residual network for shadow removal},
  author={Liu, Jiawei and Wang, Qiang and Fan, Huijie and Tian, Jiandong and Tang, Yandong},
  journal={IEEE Transactions on Neural Networks and Learning Systems},
  volume={35},
  number={11},
  pages={15857--15871},
  year={2023},
  publisher={IEEE}
}

@article{liu2023dmtn,
  title={A decoupled multi-task network for shadow removal},
  author={Liu, Jiawei and Wang, Qiang and Fan, Huijie and Li, Wentao and Qu, Liangqiong and Tang, Yandong},
  journal={IEEE Transactions on Multimedia},
  volume={25},
  pages={9449--9463},
  year={2023},
  publisher={IEEE}
}

@inproceedings{vasluianu2024ifblend,
  title={Towards image ambient lighting normalization},
  author={Vasluianu, Florin-Alexandru and Seizinger, Tim and Wu, Zongwei and Ranjan, Rakesh and Timofte, Radu},
  booktitle={European Conference on Computer Vision},
  pages={385--404},
  year={2024},
  organization={Springer}
}

@inproceedings{le2019shadow,
  title={Shadow removal via shadow image decomposition},
  author={Le, Hieu and Samaras, Dimitris},
  booktitle={Proceedings of the IEEE/CVF International Conference on Computer Vision},
  pages={8578--8587},
  year={2019}
}

@article{inoue2020learning,
  title={Learning from synthetic shadows for shadow detection and removal},
  author={Inoue, Naoto and Yamasaki, Toshihiko},
  journal={IEEE Transactions on Circuits and Systems for Video Technology},
  volume={31},
  number={11},
  pages={4187--4197},
  year={2020},
  publisher={IEEE}
}

@article{barisic2022sim2air,
  title={Sim2air-synthetic aerial dataset for {UAV} monitoring},
  author={Barisic, Antonella and Petric, Frano and Bogdan, Stjepan},
  journal={IEEE Robotics and Automation Letters},
  volume={7},
  number={2},
  pages={3757--3764},
  year={2022},
  publisher={IEEE}
}

@article{zhu2025real,
  title={Real-world remote sensing image dehazing: Benchmark and baseline},
  author={Zhu, Zeng-Hui and Lu, Wei and Chen, Si-Bao and Ding, Chris HQ and Tang, Jin and Luo, Bin},
  journal={IEEE Transactions on Geoscience and Remote Sensing},
  volume={63},
  pages={1--14},
  year={2025},
  publisher={IEEE}
}

@article{guo2012paired,
  title={Paired regions for shadow detection and removal},
  author={Guo, Ruiqi and Dai, Qieyun and Hoiem, Derek},
  journal={IEEE transactions on pattern analysis and machine intelligence},
  volume={35},
  number={12},
  pages={2956--2967},
  year={2012},
  publisher={IEEE}
}

@article{wang2004image,
  title={Image quality assessment: from error visibility to structural similarity},
  author={Wang, Zhou and Bovik, Alan C and Sheikh, Hamid R and Simoncelli, Eero P},
  journal={IEEE transactions on image processing},
  volume={13},
  number={4},
  pages={600--612},
  year={2004},
  publisher={IEEE}
}

@inproceedings{xu2025detail,
  title={Detail-preserving latent diffusion for stable shadow removal},
  author={Xu, Jiamin and Zheng, Yuxin and Li, Zelong and Wang, Chi and Gu, Renshu and Xu, Weiwei and Xu, Gang},
  booktitle={Proceedings of the IEEE/CVF Conference on Computer Vision and Pattern Recognition},
  pages={7592--7602},
  year={2025}
}

@inproceedings{chen2023activating,
  title={Activating more pixels in image super-resolution transformer},
  author={Chen, Xiangyu and Wang, Xintao and Zhou, Jiantao and Qiao, Yu and Dong, Chao},
  booktitle={Proceedings of the IEEE/CVF Conference on Computer Vision and Pattern Recognition},
  pages={22367--22377},
  year={2023}
}

@inproceedings{wang2025softshadow,
  title={SoftShadow: Leveraging Soft Masks for Penumbra-Aware Shadow Removal},
  author={Wang, Xinrui and Guo, Lanqing and Wang, Xiyu and Huang, Siyu and Wen, Bihan},
  booktitle={Proceedings of the Computer Vision and Pattern Recognition Conference},
  pages={23217--23226},
  year={2025}
}

@inproceedings{yu2023fsr,
  title={Fsr-net: Deep fourier network for shadow removal},
  author={Yu, Jun and He, Peng and Peng, Ziqi},
  booktitle={Proceedings of the 31st ACM International Conference on Multimedia},
  pages={2335--2343},
  year={2023}
}

@inproceedings{wang2025vggt,
  title={Vggt: Visual geometry grounded transformer},
  author={Wang, Jianyuan and Chen, Minghao and Karaev, Nikita and Vedaldi, Andrea and Rupprecht, Christian and Novotny, David},
  booktitle={Proceedings of the Computer Vision and Pattern Recognition Conference},
  pages={5294--5306},
  year={2025}
}

@article{yuan2026end,
  title={An end-to-end shadow removal framework with an intuitive interaction scheme},
  author={Yuan, Ding and Meng, Yuqian and Liu, Hanyang and Feng, Yachun and Zhang, Hong and Yang, Yifan},
  journal={Pattern Recognition},
  volume={170},
  pages={112001},
  year={2026},
  publisher={Elsevier}
}

@inproceedings{bochkovskiy2025depthpro,
  title={Depth pro: Sharp monocular metric depth in less than a second},
  author={Bochkovskiy, Alexey and Delaunoy, Ama{\"e}l and Germain, Hugo and Santos, Marcel and Zhou, Yichao and Richter, Stephan and Koltun, Vladlen},
  booktitle={International Conference on Learning Representations},
  volume={2025},
  pages={75602--75637},
  year={2025}
}

@inproceedings{yang2024depthanything1,
  title={Depth anything: Unleashing the power of large-scale unlabeled data},
  author={Yang, Lihe and Kang, Bingyi and Huang, Zilong and Xu, Xiaogang and Feng, Jiashi and Zhao, Hengshuang},
  booktitle={Proceedings of the IEEE/CVF conference on computer vision and pattern recognition},
  pages={10371--10381},
  year={2024}
}

@article{yang2024depthanything2,
  title={Depth anything v2},
  author={Yang, Lihe and Kang, Bingyi and Huang, Zilong and Zhao, Zhen and Xu, Xiaogang and Feng, Jiashi and Zhao, Hengshuang},
  journal={Advances in Neural Information Processing Systems},
  volume={37},
  pages={21875--21911},
  year={2024}
}

@inproceedings{wan2026eaglevision,
  title={EagleVision: a dual-stage framework with BEV-grounding-based chain-of-thought for spatial intelligence},
  author={Wan, Jiaxu and Wang, Xu and Xie, Mengwei and Zhang, Hang and Xu, Mu and Han, Yang and Yuan, Ding and Zhang, Hong and Yang, Yifan},
  booktitle={Proceedings of the IEEE/CVF Conference on Computer Vision and Pattern Recognition},
  pages={38637--38646},
  year={2026}
}

@inproceedings{wan2026online,
  title={Online navigation refinement: Achieving lane-level guidance by associating standard-definition and online perception maps},
  author={Wan, Jiaxu and Wang, Xu and Xie, Mengwei and Chang, Xinyuan and Liu, Xinran and Pan, Zheng and Xu, Mu and Zhang, Hong and Yuan, Ding and Yang, Yifan},
  booktitle={International Conference on Learning Representations},
  pages={84672--84707},
  year={2026}
}

@inproceedings{wan2025sp,
  title={SP$^2$T: Sparse Proxy Attention for Dual-stream Point Transformer},
  author={Wan, Jiaxu and Zhang, Hong and He, Ziqi and Deng, Yangyan and Wang, Qishu and Yuan, Ding and Yang, Yifan},
  booktitle={2025 IEEE/CVF International Conference on Computer Vision (ICCV)},
  pages={27885--27895},
  year={2025},
  organization={IEEE}
}

@article{zhang2026mgfnet,
  title={MGFNet: Meta Global Filter Network for multi-size image feature extraction},
  author={Zhang, Hong and Wan, Jiaxu and Song, Jianbo and Liu, Hanyang and Yuan, Ding and Yang, Yifan},
  journal={International Journal of Computer Vision},
  volume={134},
  number={3},
  pages={138},
  year={2026},
  publisher={Springer}
}

@inproceedings{caron2021emerging,
  title={Emerging properties in self-supervised vision transformers},
  author={Caron, Mathilde and Touvron, Hugo and Misra, Ishan and J{\'e}gou, Herv{\'e} and Mairal, Julien and Bojanowski, Piotr and Joulin, Armand},
  booktitle={2021 IEEE/CVF international conference on computer vision (ICCV)},
  pages={9630--9640},
  year={2021},
  organization={IEEE}
}

@article{oquab2023dinov2,
  title={Dinov2: Learning robust visual features without supervision},
  author={Oquab, Maxime and Darcet, Timoth{\'e}e and Moutakanni, Th{\'e}o and Vo, Huy and Szafraniec, Marc and Khalidov, Vasil and Fernandez, Pierre and Haziza, Daniel and Massa, Francisco and El-Nouby, Alaaeldin and others},
  journal={arXiv preprint arXiv:2304.07193},
  year={2023}
}

% ==================== Appendix ====================
\clearpage
\appendix
\setcounter{secnumdepth}{2}
\setcounter{tocdepth}{2}
\setcounter{section}{0}
\setcounter{subsection}{0}
\setcounter{figure}{0}
\setcounter{table}{0}
\setcounter{equation}{0}
\setcounter{algorithm}{0}
\renewcommand{\thefigure}{S.\arabic{figure}}
\renewcommand{\thetable}{S.\arabic{table}}
\renewcommand{\theequation}{S.\arabic{equation}}
\renewcommand{\thealgorithm}{S.\arabic{algorithm}}
\makeatletter
\renewcommand{\addcontentsline}[3]{%
  \addtocontents{#1}{%
    \protect\contentsline{#2}{#3}{\thepage}{}%
  }%
}
\makeatother
\onecolumn
\begin{center}
  {\LARGE\bfseries Appendix\par}
  % \vspace{6pt}
  % {\Large GeoSurprise: Geometry-Aware Spatial Surprise Diffusion for Low-Altitude Remote Sensing Shadow Removal\par}
\end{center}
\renewcommand{\contentsname}{Contents}
\begingroup
  \linespread{1.10}\selectfont
  \tableofcontents
\endgroup
\twocolumn

\section{Dataset Questions and Answers}
\label{sec:appendix_qa}

We provide a Q\&A section to help readers better understand our dataset.

\subsection{Motivation}

\subsubsection{For what purpose was the dataset created? } 
LARS imagery is increasingly used in urban visual applications, yet publicly available real paired shadow-removal datasets remain scarce and limited in scene diversity, land-cover coverage, and spatial-resolution range. CCSR was therefore created to provide diverse real-world shadow/shadow-free pairs for supervised training and evaluation at both patch and high-resolution levels, facilitating the development of practical LARS shadow-removal methods.

\subsubsection{What is the difference between this dataset and others?} 
Unlike existing real paired shadow-removal datasets, CCSR targets diverse urban LARS scenes and offers a greater scale, land-cover diversity, and resolution coverage. It contains 11{,}372 aligned patch pairs, 74 high-resolution pairs at 2K+ and 4K+ resolutions, and spans 4.44~km$^2$. CCSR further supports high-resolution evaluation, which is of broad and significant practical relevance to LARS applications.

\subsection{Collection}

\subsubsection{Where was the dataset collected?}
The dataset was collected in Kunshan, China, across five representative urban scene categories: campuses, industrial areas, residential areas, forest parks, and commercial districts. The surveyed areas cover approximately 4.44~km$^2$ in total.

\subsubsection{Who collected the dataset and was it collected legally?}
The aerial imagery was acquired by a qualified professional surveying and mapping company commissioned by our research team. The company holds the required operational qualifications and certifications, and all data collection activities complied with the applicable laws and regulations of the collection area.

\subsubsection{Who was involved in the data collection process (e.g., students, crowd workers, contractors)?} 
The data collection process involved professional UAV pilots responsible for aerial acquisition, a specialized processing team responsible for data cleaning and preprocessing, and faculty members and students from our research team responsible for supervising the collection procedure and verifying data quality.

\subsection{Distribution}

\subsubsection{Does the distribution of this dataset comply with the relevant national regulations?}
The dataset will be distributed in compliance with applicable national laws and regulations. Only data reviewed and approved for public release will be made available.

\subsubsection{Will the dataset be distributed to third parties outside the entity (e.g., company, institution,
organization) on behalf of which the dataset was created?} Yes, this dataset can be obtained online after the application is approved.

\subsubsection{How will the dataset be distributed (for example, tarball on website, API, GitHub)?} The dataset will be released on GitHub and ModelScope after access applications are reviewed and approved.

\subsection{Maintenance}

\subsubsection{Who will be supporting/hosting/maintaining the dataset?} The authors will support, host, and maintain the dataset.

\subsubsection{How can the owner / curator / manager of the dataset be contacted (e.g., email address)?} The authors can be contacted via the email address.

\subsubsection{Is there an erratum?} No. No known errata exist at the time of submission. Any future corrections will be documented on the project page.

\subsubsection{Will the dataset be updated (e.g., to correct labeling errors, add new instances, delete instances)?} Yes. The dataset will be updated promptly if issues are identified or new data become available.

\subsubsection{Will older versions of the dataset continue to be supported/hosted/maintained?} Yes. Older versions will remain available for reproducibility and comparison.

\subsubsection{If others want to extend/augment/build on/contribute to the dataset, is there a mechanism for
them to do so? } Yes. We will provide contribution guidelines on the CCSR project page or repository.

\subsection{Composition}

\subsubsection{What do the instances that comprise the dataset represent?} 
Each instance represents an aligned shadow/shadow-free image pair captured from the same urban area under different illumination conditions, provided as either a high-resolution pair or a patch pair.

\subsubsection{How many instances are there in total (of each type, if appropriate)?} 
CCSR contains 11,372 aligned patch pairs, including 10,215 training pairs and 1,157 patch-level test pairs. It additionally provides 74 large-format test pairs for high-resolution evaluation.

\subsubsection{Are relationships between individual instances made explicit?} 
Yes. Each shadow image is paired with its corresponding shadow-free reference through consistent file naming, while source-level separation is maintained between the training and test sets.

\subsubsection{Are there recommended data splits (for example, training, development / validation, testing)?} Yes. We have partitioned our dataset into three splits: training, patch-level testing (CCSR-P), and high-resolution testing (CCSR-H).

\subsection{Use}

\subsubsection{What (other) tasks could the dataset be used for? } 
Besides shadow removal, CCSR can support shadow detection, illumination correction, and outdoor relighting, and may facilitate robustness evaluation of downstream LARS tasks such as semantic segmentation, object detection, and urban mapping under varying shadow conditions.

% ============================================================================
\section{\hspace*{-0.35em}CrabCity Shadow Removal Dataset (CCSR)}
\label{app:dataset}

\subsection{Motivation}
\label{app:dataset_motivation}

\begin{figure*}[t]
  \centering
  \includegraphics[width=1.0\textwidth]{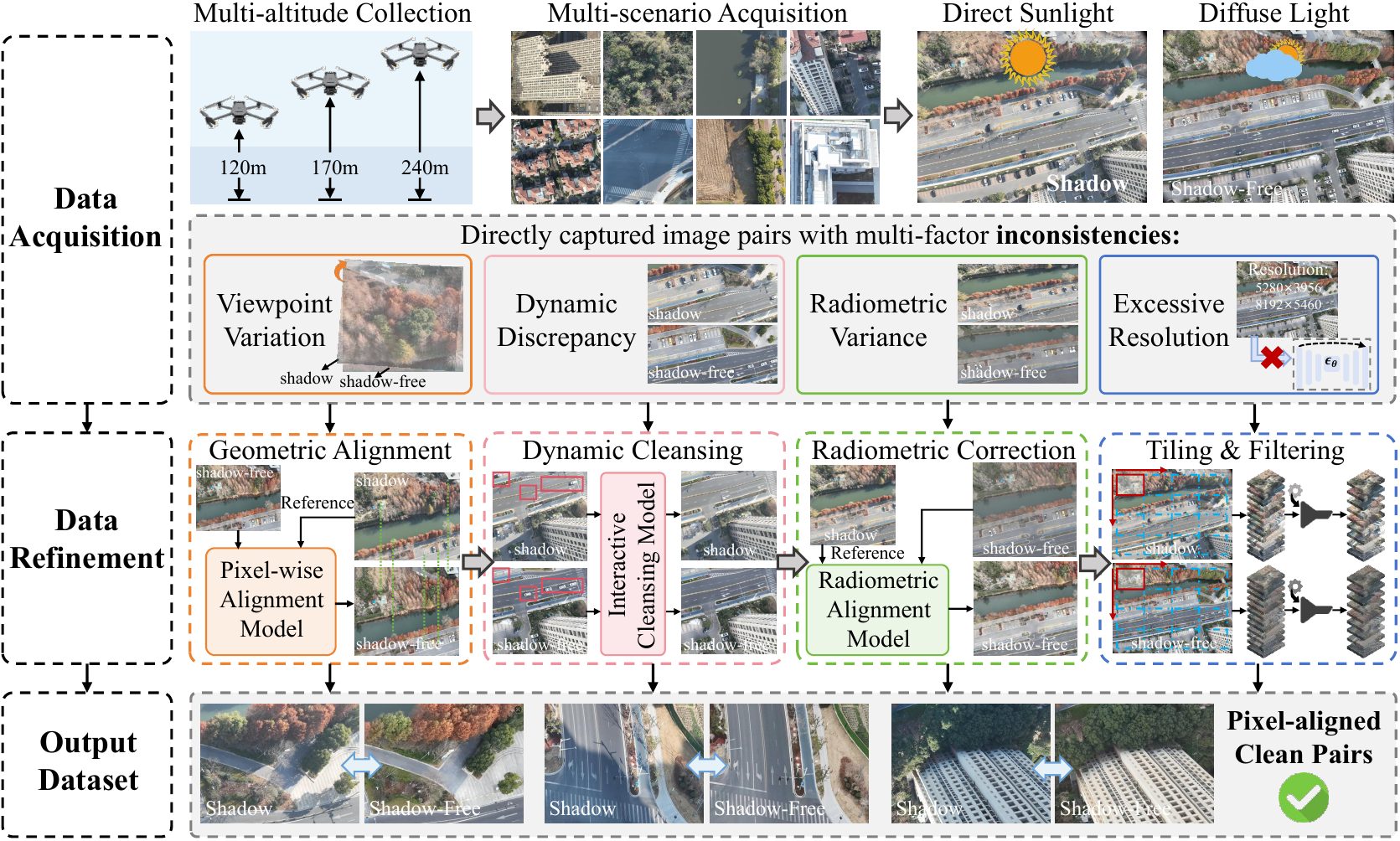}
  \caption{{Construction pipeline of \ks.} The pipeline comprises two stages: data acquisition and data refinement. In the acquisition stage, raw shadow/shadow-free image pairs are collected through repeated aerial imaging under direct and diffuse illumination. In the refinement stage, the raw pairs undergo geometric alignment, dynamic cleansing, radiometric correction, and tiling with filtering, resulting in clean and spatially aligned paired patches.}
  \label{fig:app_dataset_pipeline}
\end{figure*}

\subsubsection{Background.}
Paired shadow and shadow-free images are essential for supervised shadow removal. However, most existing paired datasets are collected from ground-level natural scenes and do not match the imaging conditions of low-altitude remote sensing (LARS). Ground-level images are usually captured from a horizontal or near-horizontal viewpoint, where shadows are mainly produced by nearby objects and occupy a limited part of the image. In contrast, LARS images are captured from nadir or oblique-downward viewpoints and contain complex spatial relations among buildings, trees, roads, water, and other land-cover types. These differences in viewpoint and shadow formation lead to different object layouts, scales, and the relationships between cast shadows and elevated objects. Moreover, dark surfaces such as water, asphalt roads, vegetation, and dark roofs may have colors similar to those of shadow regions. Models trained on ground-level datasets may therefore incorrectly brighten naturally dark objects. These differences make ground-level benchmarks insufficient for training and evaluating shadow removal methods under real LARS conditions.

\subsubsection{Limitations of UAV-SC.}
As a widely used real-world paired benchmark, UAV-SC~\cite{luo2023escnet} has played an important role in advancing shadow removal for low-altitude remote sensing imagery. However, its ability to represent complex LARS scenes remains limited. First, UAV-SC covers a relatively narrow range of land-cover types and scene structures, with limited representation of forests, water bodies, dense urban blocks, and very tall structures. It therefore cannot fully reflect the large variations in surface appearance, object scale, and shadow geometry found in practical LARS imagery. Second, although UAV-SC contains thousands of cropped image pairs, many training samples focus on a single dominant land-cover type. A large number of patches therefore does not necessarily provide sufficient scene diversity or capture the complex coexistence of multiple land-cover types in LARS images. Third, dynamic objects are not fully handled during pair construction. In particular, vehicles may appear at different positions in the shadow and reference images because the two images are captured at different times. Such misalignment introduces supervision noise unrelated to shadows and may cause ghosting, structural changes, or incorrect color restoration. These limitations motivate us to construct a new LARS dataset with broader scene coverage, more diverse combinations of land-cover types and object heights, and cleaner paired supervision through the removal or masking of dynamic objects.

\subsubsection{CrabCity Shadow Removal Dataset (\ks).}
To bridge these gaps, we construct the CrabCity Shadow Removal Dataset (CCSR), a real-world urban paired dataset for shadow removal in low-altitude remote sensing imagery. CCSR contains 11,372 aligned shadow/shadow-free patch pairs collected from an imaging area of approximately 4.44~$\mathrm{km}^2$. It also provides images at multiple spatial resolutions, with high-resolution samples of up to 4{,}140$\times$2{,}719 pixels. Beyond its larger scale, CCSR covers more diverse land-cover types and scene structures through images captured by multiple sensors at different flight altitudes. By applying different downsampling ratios, patches of the same size can represent varied ground coverage, object scales, and land-cover combinations, resulting in richer scene content and shadow patterns that better reflect the complexity of practical LARS imagery. In addition, dynamic objects and other temporal inconsistencies are explicitly handled during dataset construction, reducing misalignment between shadow and shadow-free images and avoiding supervision noise caused by moving vehicles and transient objects. CCSR therefore provides more diverse scenes, richer training information, and cleaner paired supervision, offering a reliable benchmark for advancing shadow removal in practical LARS applications. The complete construction pipeline is summarized in Fig.~\ref{fig:app_dataset_pipeline}, which comprises two stages: data acquisition and data refinement.

\begin{table}[t]
    \centering
    \setlength{\tabcolsep}{4pt}
    \begin{tabular*}{\linewidth}{@{\extracolsep{\fill}}lcc@{}}
        \toprule
        Setting & DJI M3E & Zenmuse P1 \\
        \midrule
        Sensor size & 4/3-inch CMOS & Full-frame CMOS \\
        Pixel size & 3.3~$\mu$m & 4.4~$\mu$m \\
        Focal length  & 12~mm & 35~mm  \\
        Flight height & 120/170~m  & 240~m \\
        Native resolution & 5280$\times$3956 & 8192$\times$5460 \\
        \bottomrule
    \end{tabular*}
    \caption{{Devices and flight settings used for CCSR.}}
    \label{tab:app_sensor_settings}
\end{table}

\subsection{Dataset Acquisition}
\label{app:dataset_acquisition}

\subsubsection{Collection Area of CCSR.}
CCSR was collected in Kunshan, China, across five representative urban scene categories: campuses, residential areas, industrial areas, commercial districts, and forest parks. Each category contains distinctive land-cover types. Campus scenes include low-rise sparse buildings, playgrounds, lawns and rooftops; residential scenes contain dense low-rise buildings, high-rise building clusters, and parking lots; industrial scenes cover roads, water bodies, factories, bare soil, and unpaved surfaces; commercial scenes include isolated high-rise buildings, paved areas, and urban green spaces; and forest-park scenes comprise dense vegetation, small open areas, and narrow forest trails. Each patch contains one or more land-cover types, capturing the complex spatial composition of urban environments. The resulting \ks covers hard-edged building shadows, fragmented vegetation shadows, and intrinsically dark surfaces, thereby presenting diverse shadow patterns and ambiguity between shadow-induced attenuation and intrinsically dark non-shadow regions.

\subsubsection{Multi-temporal Data Acquisition.}
We collect paired shadow and shadow-free images through repeated aerial surveys assisted by real-time kinematic (RTK) positioning. For each area, a predefined route is revisited under complementary illumination conditions. Shadow images are captured on clear days, when direct sunlight produces distinct cast shadows, while their shadow-free references are acquired under diffuse or weak direct illumination, such as overcast conditions or periods near sunset. Candidate pairs are collected within 48 hours to reduce seasonal and structural changes. During repeated flights, the trajectory, shooting interval, viewing angle, focal setting, and camera configuration are kept as consistent as possible. To increase spatial-scale and imaging diversity, we use two visible-light sensors at multiple flight heights. The DJI Mavic 3 Enterprise is operated at 120~m and 170~m, while the Zenmuse P1 is operated at 240~m. Images captured at lower altitudes preserve fine object structures and sharp shadow boundaries, whereas higher-altitude flights provide wider spatial coverage and capture larger-scale shadow patterns. The detailed acquisition settings are summarized in Table~\ref{tab:app_sensor_settings}.

\subsubsection{Multi-factor Inconsistencies in Raw Pairs.} Despite careful control during data collection, the directly captured multi-temporal image pairs still contain several inconsistencies and are not immediately suitable for supervised learning. (1) Viewpoint variation. Small differences in flight path, camera pose, and viewing direction may cause clear spatial shifts, preventing pixel-level alignment between the paired shadow and shadow-free images. (2) Dynamic discrepancy. Moving objects, such as vehicles and pedestrians, may appear at different positions or only in one of the paired images, breaking pixel-level correspondence and introducing changes unrelated to shadows. (3) Radiometric variance. Changes in sunlight, weather conditions, and camera settings may lead to global or local brightness and color differences that are not caused by shadows. (4) Excessive resolution. The large size of the raw images increases the difficulty and computational cost of model training and direct full-resolution inference. These issues require a dedicated processing pipeline to construct reliable paired samples for supervised shadow removal.

\begin{figure*}[t]
\centering
\includegraphics[width=1.0\textwidth]{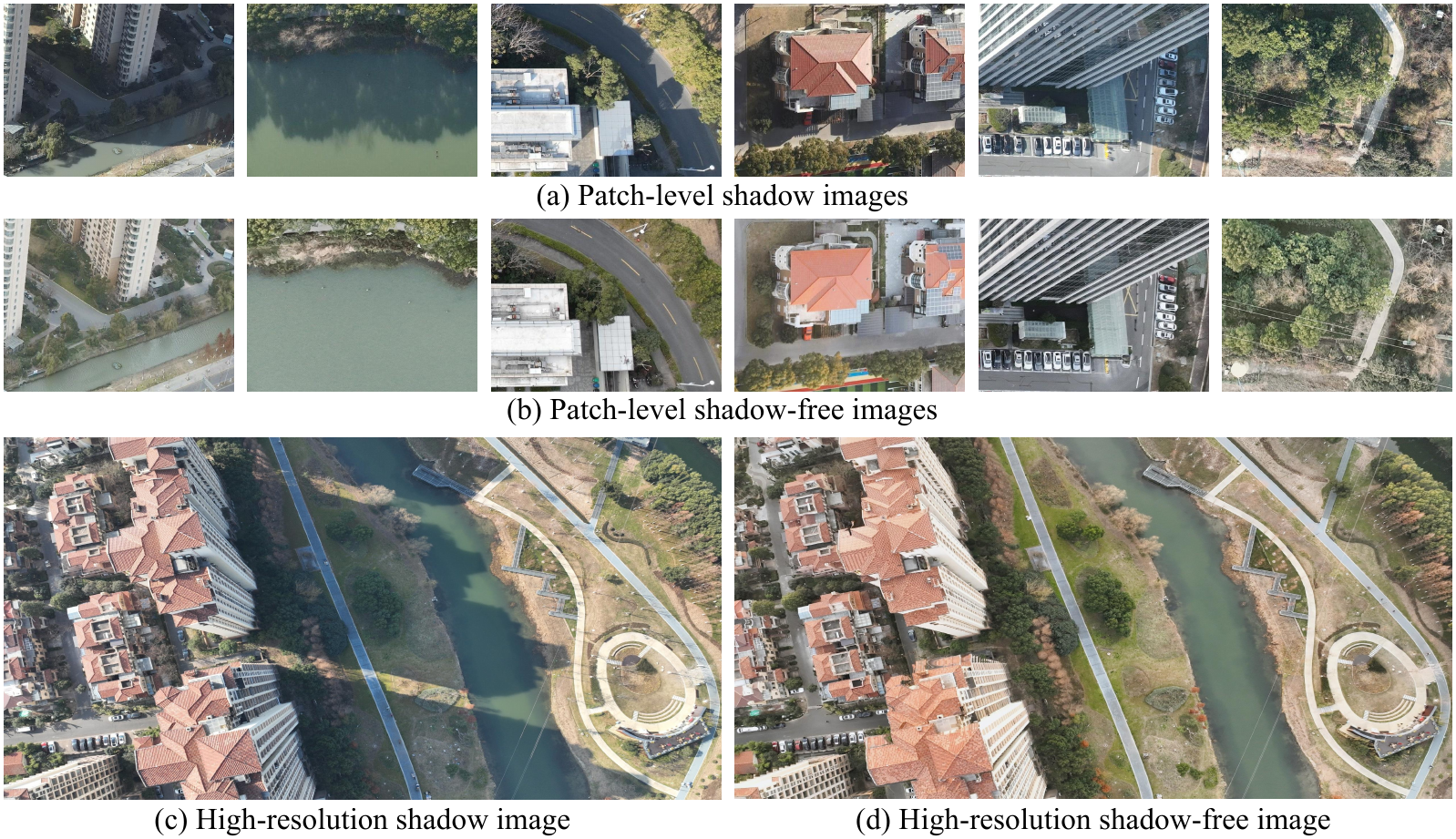}
\caption{{Examples of CCSR.} (a) and (b) present patch-level shadow/shadow-free image pairs, whereas (c) and (d) present high-resolution pairs. The examples cover diverse urban land-cover types and shadow patterns, including residential buildings, water bodies, roads, rooftops, commercial buildings, and forest trails.}
\label{fig:ccsr-visualtzation}
\end{figure*}

\subsection{Data Refinement}
\label{app:dataset_refinement}

The raw multi-temporal pairs are affected by multiple sources of inconsistency and therefore cannot be used directly for model training or evaluation. To convert these raw captures into reliable paired samples, we employ a four-stage processing pipeline consisting of geometric alignment, dynamic cleansing, radiometric correction, and patch tiling with quality filtering.

\subsubsection{Geometric Alignment.}
\label{app:alignment}

Geometric alignment is first performed to correct viewpoint-induced spatial offsets and establish pixel-level correspondence between each shadow image and its shadow-free reference. Because the directly captured images are at approximately 8K/5K resolution and exceed the practical input capacity of the matching model, we downsample the paired images prior to alignment. Besides making dense matching computationally feasible, this design allows each subsequent fixed-size patch to cover a larger scene area and thus contain richer contextual content. We then use the shadow image as the geometric reference and employ RoMa~\cite{edstedt2024roma} to estimate correspondences between the paired images. The shadow-free image is warped into the coordinate system of the shadow image. Regions affected by boundary padding, non-overlapping fields of view, unreliable correspondences, or severe vignetting are subsequently removed. Using the shadow image as the fixed reference ensures that the supervision is expressed in the coordinates where the cast shadows are observed.

\subsubsection{Dynamic Cleansing.}
\label{app:dynamic_cleansing}

Dynamic cleansing is subsequently performed to remove temporal content discrepancies caused by moving objects, thereby retaining illumination variation as the primary difference within each pair. Vehicles, pedestrians, and other dynamic objects may appear at different positions or only in one image, breaking pixel-level correspondence and introducing misleading supervision. We manually annotate these inconsistent regions and use generative image inpainting to repair the mismatched content. The operation is restricted to the affected regions to preserve the surrounding static scene and prevent the restoration network from learning object appearance or disappearance as part of the shadow-removal process.

\subsubsection{Radiometric Correction.}
\label{app:radiometric}

Radiometric correction is then performed to suppress global appearance differences unrelated to shadows and retain shadow removal as the primary learning objective. Variations in weather conditions, solar elevation, atmospheric scattering, and camera exposure may cause the shadow-free reference to differ globally from the shadow image in brightness and color. Without correction, the model may learn global exposure or white-balance transformations rather than shadow-specific restoration. We therefore normalize the shadow-free reference using radiometric statistics estimated primarily from corresponding non-shadow regions identified in the shadow image, where the paired images are expected to depict the same surface reflectance. This correction reduces systematic discrepancies in brightness, tone, color temperature, and saturation without enforcing exact pixel-wise consistency outside the shadow regions. It thereby preserves natural appearance variations while ensuring that shadow recovery remains the dominant supervision signal.

\subsubsection{Tiling and Filtering.}
\label{app:tiling_filtering}

Tiling and quality filtering are finally performed to construct training samples with diverse scene coverage while removing unreliable or redundant pairs. After geometric alignment, dynamic cleansing, and radiometric correction, the paired images are cropped into 640$\times$480 patches. Owing to the use of multiple sensors and flight altitudes during data acquisition, as well as the downsampling applied before alignment, a fixed-size patch may correspond to different ground coverage and contain scene content at varying spatial scales. Consequently, the generated patches range from fine-grained local structures to broader scenes containing multiple land-cover types and objects, thereby increasing the diversity of spatial context available for model training. We then filter the patches according to shadow coverage, information entropy, registration quality, visible artifacts, and content redundancy. Samples with almost no shadow, nearly complete shadow coverage, limited texture, severe geometric artifacts, or near-duplicate content are selectively removed. A small number of low- and high-shadow-coverage samples are nevertheless retained to preserve the natural range of shadow conditions. Meanwhile, a set of large-format image pairs is retained separately for scene-level evaluation. The resulting dataset contains 11,372 aligned shadow/shadow-free patch pairs and 74 high-resolution image pairs, with resolutions ranging from 2{,}520$\times$1{,}560 to 4{,}140$\times$2{,}719 pixels, with examples shown in Figure~\ref{fig:ccsr-visualtzation}.

\begin{figure}[t]
  \centering
  \includegraphics[width=\linewidth]{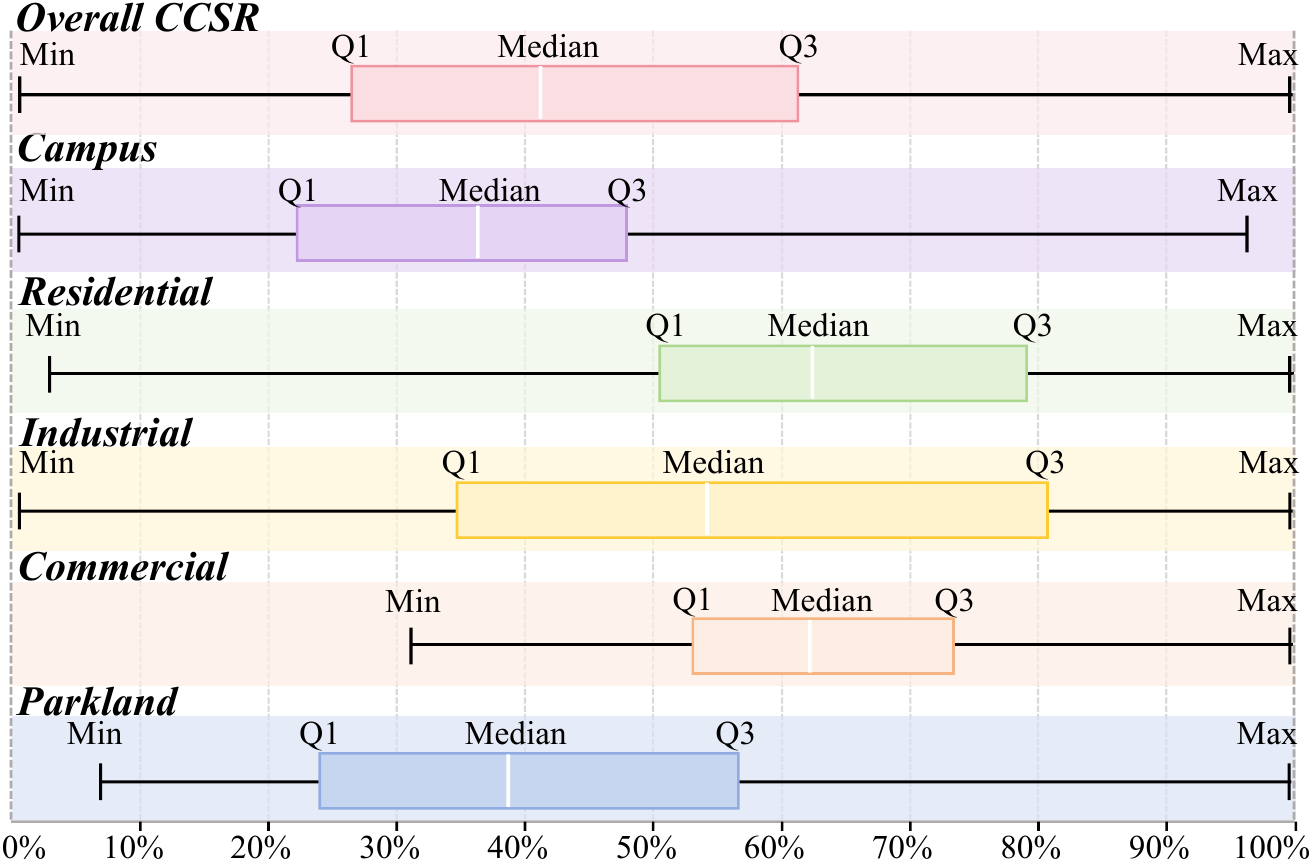}
  \caption{Shadow-coverage distribution in \ks. The box plots show the shadow-coverage ratios on the overall \ks and five urban functional scenes. Each box reports the minimum, first/third quartile (Q1/Q3), median, and maximum.}
  \label{fig:shadow_coverage}
\end{figure}

\subsection{Dataset Statistics}
\label{app:dataset_summary}

This section presents the key statistical characteristics of \ks, including the dataset split, pair-alignment quality, shadow-coverage distribution, and shadow-intensity distribution. Together, these analyses characterize the dataset composition and the diversity of shadow conditions represented in the collected samples.

\subsubsection{Pairs alignment.}
Quantitative inspection confirms the reliability of the refined pairs: $98.7\%$ of pairs achieve a mean alignment error $\le 1$~px after RoMa registration, 

\subsubsection{Dataset Split.}

\begin{figure}[t]
  \centering
  \includegraphics[width=\linewidth]{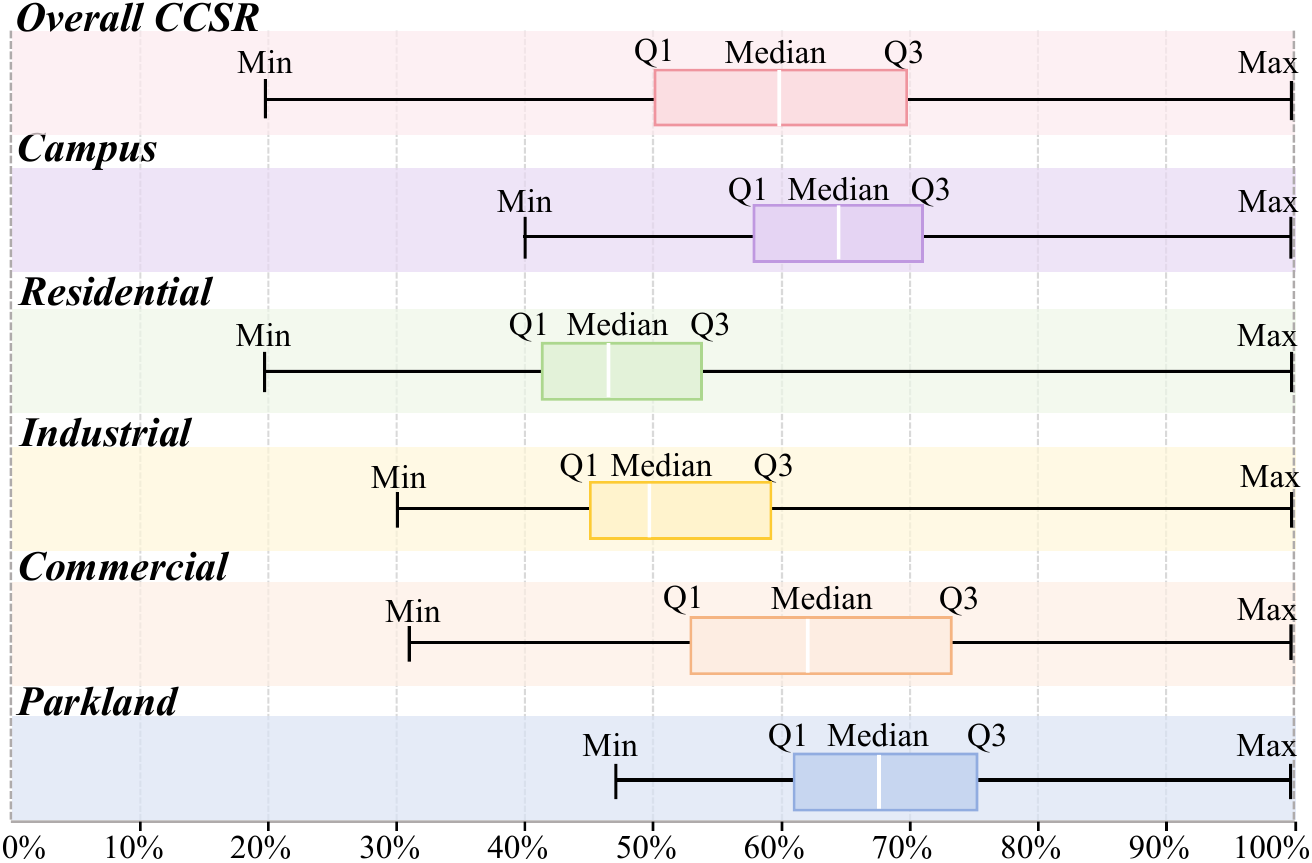}
  \caption{Shadow-intensity distribution in \ks. The box plots show relative shadow attenuation on the overall \ks and five urban functional scenes. Each box reports the minimum, first/third quartile (Q1/Q3), median, and maximum.}
  \label{fig:shadow_intensity}
\end{figure}

\begin{table*}[t]
    \centering
    \small
    \setlength{\tabcolsep}{2.2pt}
    \begin{tabular*}{\linewidth}{@{\extracolsep{\fill}}lcccc@{}}
        \toprule
        Property  & ISTD/ISTD+ & SRD & UAV-SC & \ks \\
        \midrule
        LARS & \ding{55} & \ding{55} & \ding{51} & \ding{51} \\
        Training pairs & 1330 & 2680 & 5,771 & 10,215 \\
        Patch-level test pairs & 540 & 408 & -- & 1,157 \\
        High-resolution test pairs & -- & -- & 30 & 74 \\
        Scene categories & -- & -- & 4 & 5 \\
        Ground sampling distance & -- & -- & 3--4~cm/pixel & 3--5~cm/pixel \\
        Flight heights & -- & -- & 120--200~m & 120--240~m \\
        Native resolution & -- & -- & 4056$\times$2280--6000$\times$4000 & 5280$\times$3956-- 8192$\times$5460 \\
        Training patch size & 640$\times$480 & 840$\times$640 & 512$\times$512 & 640$\times$480 \\
        Test size & 640$\times$480 & 840$\times$640& 1536$\times$1536/1792$\times$1792/2048$\times$2048 & 640$\times$480/2520$\times$1560/4140$\times$2719 \\
        Shadow-coverage span & 0.19\%--94.57\% & 0--89.94\%& 0.09\%--100\% & 0.03\%--100\%  \\ 
        Shadow-intensity span & 14.11\%--100\% & 21.84\%--100\% & 22.83\%--100\% & 19.90\%--100\% \\ 
        \bottomrule
    \end{tabular*}
    \caption{{Comparison of real paired shadow-removal datasets.} ISTD/ISTD+ and SRD contain ground-level natural images, whereas UAV-SC and \ks are collected in LARS scenes.}
    \label{tab:dataset_comparisons}
\end{table*}

After geometric alignment, dynamic-object cleansing, and radiometric correction, we retain over 1K spatially non-adjacent high-resolution shadow/shadow-free image pairs, with resolutions ranging from approximately 2K to 4K. To construct a representative and reliable test set, we manually select approximately 10\% of the pairs from each functional scene category, prioritizing scene diversity, representative shadow characteristics, and high image quality. The selected test images are verified to contain no source-level overlap with the training data. Specifically, the split is performed at the high-resolution image-pair level before patch generation: patches derived from the selected pairs are used exclusively for evaluation, whereas those from the remaining pairs are used for training. This protocol ensures strict source-level separation between the training and test sets.

The finalized \ks dataset contains 11,372 aligned shadow/shadow-free patch pairs at a resolution of 640$\times$480, including 10,215 training pairs and 1,157 patch-level test pairs, with the latter constituting \ks-P. From the same held-out source pool used to construct \ks-P, we further select 74 representative high-resolution pairs, with resolutions ranging from 2{,}520$\times$1{,}560 to 4{,}140$\times$2{,}719. After cropping invalid or unreliable boundary regions, these pairs constitute \ks-H for large-format inference evaluation. Therefore, \ks-P and \ks-H provide complementary patch-level and high-resolution evaluation settings, respectively, while both remain source-disjoint from the training set.

\subsubsection{Pair-Alignment Quality.}

\begin{table*}[t]
\centering
{
\setlength{\tabcolsep}{6.5pt}
\begin{tabular}{lccccc}
\toprule
Split & Keypoint Error (px) $\downarrow$ & PCK@1 px (\%) $\uparrow$ & PCK@2 px (\%) $\uparrow$ & Global Error (px) $\downarrow$ & Pairs $\le 1$~px (\%) $\uparrow$ \\
\midrule
Train  & 0.383 & 88.73 & 97.85 & 0.147 & 98.63 \\
CCSR-P & 0.371 & 89.40 & 97.91 & 0.136 & 99.28 \\
CCSR-H & 0.341 & 89.16 & 97.49 & 0.140 & 100.00 \\
Full CCSR & 0.380 & 88.82 & 97.86 & 0.144 & 98.71 \\
\bottomrule
\end{tabular}
}
\caption{Geometric pair-alignment evaluation on CCSR. Keypoint Error and PCK@1/@2 px measure local displacement at matched structural keypoints; Global Error and Pairs $\le 1$~px measure whole-image alignment on a uniform $9{\times}9$ grid (percentage of reliably assessed pairs whose 95th-percentile grid displacement is within $1$~px).}
\label{tab:s_alignment}
\end{table*}

To verify the geometric alignment of CCSR, we evaluate all 11,446 image pairs using illumination-robust structural matching. Specifically, we extract RootSIFT features at native resolution, establish correspondences via mutual nearest-neighbor matching, and fit a similarity transform using RANSAC to reject outliers. We assess alignment from both local and global perspectives: (1) \emph{local keypoint accuracy}, measured by the median displacement of matched inliers (\emph{Keypoint Error}) and the percentage of keypoints within $1$ and $2$ pixels (\emph{PCK@1/@2 px}); and (2) \emph{global image-wide accuracy}, measured by applying the fitted transform to a uniform $9{\times}9$ grid across the entire image to obtain the median global displacement (\emph{Global Error}) and the proportion of image pairs whose 95th-percentile grid displacement stays within $1$~px (\emph{Pairs $\le 1$~px}). 

As shown in Table~\ref{tab:s_alignment}, all three splits achieve sub-pixel alignment: the median keypoint error is $0.341$--$0.383$~px (with roughly $89\%$ of keypoints within $1$~px and $97.5\%$--$97.9\%$ within $2$~px), while the median global error is only $0.136$--$0.147$~px. Notably, among the reliably assessed pairs, $98.38\%$ of training pairs, $99.28\%$ of CCSR-P pairs, and $100.00\%$ of CCSR-H pairs maintain whole-image alignment within $1$~px under the stricter 95th-percentile criterion. Furthermore, across the full CCSR dataset, $98.7\%$ of pairs achieve a mean alignment error within $1$~px, confirming high geometric fidelity across both patch-level and high-resolution splits.

\subsubsection{Shadow-Coverage Distribution.}

To characterize the amount and scene-wise variation of cast shadows in \ks, we estimate the shadow coverage of each patch using the shadow mask jointly predicted by \method. Let ${M}\in\{0,1\}^{H\times W}$ denote the predicted shadow mask. The shadow-coverage ratio is defined as
\begin{equation}
    r_{\mathrm{cov}} = \frac{1}{HW} \sum_{p\in\Omega} M(p) \times 100\%.
\end{equation}
where $\Omega$ denotes the image domain, with $M(p)=1$ indicating a shadow pixel. 

We compute $r_{\mathrm{cov}}$ for all patches and summarize its distribution over the entire dataset and the five urban functional scene categories. As shown in Fig.~\ref{fig:shadow_coverage}, \ks spans a wide range of shadow coverage, from sparsely shadowed patches to samples that are almost entirely covered by shadows. Across the overall dataset, the median coverage is approximately 41\%, with the middle 50\% of samples ranging from 26\% to 61\%, indicating that the distribution is not concentrated within a narrow interval. Among the scene categories, industrial scenes exhibit particularly large variation, whereas residential scenes generally contain higher shadow coverage. These statistics demonstrate the substantial diversity of shadow extent represented in \ks.

\subsubsection{Shadow-Intensity Distribution.}
We further characterize the diversity of shadow attenuation in \ks using the jointly estimated shadow mask $M$ and the aligned shadow/shadow-free image pairs. Let $Y_{\mathrm{s}}$ and $Y_{\mathrm{f}}$ denote the grayscale luminance of the shadow image and its shadow-free reference, respectively, and let $\Omega_{\mathrm{s}}=\{p\mid M(p)=1\}$ denote the predicted shadow region. The relative shadow-attenuation ratio is defined as
\begin{equation}
    r_{\mathrm{att}} =
    \frac{1}{|\Omega_{\mathrm{s}}|}
    \sum_{p\in\Omega_{\mathrm{s}}}
    \min\left(
    \frac{Y_{\mathrm{s}}(p)+\epsilon}
     {Y_{\mathrm{f}}(p)+\epsilon}, 1 \right)
    \times 100\%.
\end{equation}
where $\epsilon$ is a small constant for numerical stability. The pixel-wise ratios are clipped to [0,1] to suppress values caused by residual radiometric differences or local misalignment. By comparing corresponding pixels in the aligned image pair, $r_{\mathrm{att}}$ measures the relative luminance retained under shadow while reducing the influence of inherent appearance differences among land-cover types. A lower value indicates stronger illumination attenuation and thus a more pronounced shadow.

Figure~\ref{fig:shadow_intensity} shows that CCSR covers a broad range of relative shadow attenuation strengths. The attenuation ratios in \ks span a broad range, covering substantially attenuated shadows as well as shadow regions with only moderate luminance reduction. Across the full dataset, the median ratio is approximately 60\%, with the middle 50\% of samples ranging from about 50\% to 70\%. Residential scenes generally exhibit lower ratios, whereas parkland scenes show higher relative luminance ratios, indicating different degrees of scene-relative attenuation across urban environments. Overall, these statistics demonstrate the diversity of relative shadow attenuation across different urban scenes.

\subsection{Comparison with Other Datasets}

We compare \ks with existing real paired outdoor shadow-removal datasets, including ISTD/ISTD+~\cite{wang2018stacked, le2019shadow}, SRD~\cite{qu2017deshadownet}, and UAV-SC~\cite{luo2023escnet}. ISTD/ISTD+ and SRD consist of ground-level natural images, whereas UAV-SC and \ks target LARS scenes. As shown in Table~\ref{tab:dataset_comparisons}, LARS datasets generally provide larger data scales and higher image resolutions than the ground-level counterparts. Within the LARS setting, UAV-SC and \ks have comparable centimeter-level ground sampling distances and broadly similar flight-height ranges, but differ substantially in dataset scale, scene diversity, data construction, and evaluation protocols. UAV-SC serves as a widely adopted public benchmark, while \ks expands the available paired training data and supports both patch-level and high-resolution evaluation.

Specifically, UAV-SC provides 5,771 training pairs from four scene categories, whereas \ks contains 10,215 training pairs across five urban functional categories, representing a 77.01\% increase. Its broader scene composition captures more diverse combinations of urban surfaces and shadow patterns, including water bodies, dense low-rise buildings, high-rise structures, and heavily vegetated areas. Moreover, \ks is constructed from higher-resolution native imagery. Before alignment, the images are appropriately downsampled to satisfy the input constraints of the registration model while increasing the ground coverage represented by each fixed-size patch. Consequently, individual patches contain richer spatial context and more diverse land-cover compositions rather than isolated objects or homogeneous surfaces. Dynamic-object cleansing is further incorporated into the refinement pipeline to reduce non-shadow discrepancies between paired images. For evaluation, \ks provides 1,157 patch-level test pairs and 74 high-resolution test pairs, with resolutions up to 4{,}140$\times$2{,}719. Compared with the maximum 2{,}048$\times$2{,}048 evaluation resolution of UAV-SC, this corresponds to a 168.38\% increase in pixel count, enabling assessment at both patch and high-resolution levels. Meanwhile, UAV-SC and \ks exhibit similarly broad shadow distributions, spanning sparsely shadowed scenes to images with nearly complete shadow coverage and covering comparable ranges of relative luminance attenuation and shadow intensity. Overall, \ks complements UAV-SC by substantially expanding the scale, urban-scene diversity, data refinement, and evaluation scope of real-world paired LARS shadow-removal data, while maintaining comparably broad shadow-content distributions.

% ============================================================================
\section{GeoSurprise}
\label{app:method}

\subsection{Motivation}
\label{app:motivation}

LARS imagery is typically acquired from nadir or oblique aerial views and covers broad urban areas at high spatial resolution. Under these imaging conditions, cast shadows produced by elevated objects and structures, such as buildings and trees, are among the most prominent illumination degradations. These shadows are projected onto lower receiving surfaces, including roads, lawns, low-rise rooftops, and vegetation. Although urban scenes contain diverse land-cover types, most shadow-receiving surfaces exhibit locally coherent geometry and appearance. For example, roads, rooftops, and ground planes are often approximately continuous within a local neighborhood and present similar textures or repeated structural patterns.

According to the Retinex formulation~\cite{land1971retinex, guo2023shadowformer}, an observed image can be decomposed into surface reflectance and illumination. Accordingly, a shadow image can be expressed as
\begin{equation}
    I_{\mathrm{s}}= \left[ \widehat M \odot L_{\mathrm{s}} + (1-\widehat M)\odot L_{\mathrm{ns}} \right]\odot \rho.
\label{eq:shadow-formation}
\end{equation}
where $\rho$ denotes the intrinsic surface reflectance, $\widehat M\in\{0,1\}$ is the shadow mask, and $L_{\mathrm{s}}$ and $L_{\mathrm{ns}}$ denote the illumination in shadow and non-shadow regions, respectively. Under this simplified image-formation model, cast shadows primarily attenuate illumination while leaving the intrinsic reflectance of the underlying surface unchanged. Consequently, within a locally geometry-consistent surface neighborhood, a shadowed location may exhibit anomalous illumination attenuation relative to nearby geometrically compatible regions. The key cue is therefore not darkness itself, but whether the observed attenuation is consistent with the local surface context. In addition, it should be noted that material variations within the same geometric surface may also produce similar luminance deviations. GeoSurprise therefore incorporates semantic cues to mitigate such material-induced ambiguity during restoration.

To address this ambiguity, we propose GeoSurprise, which estimates Spatial Surprise (SpS) to measure neighborhood-relative anomalous attenuation on locally geometry-consistent surfaces, and combines it with semantic cues to mitigate the material-induced over-correction during restoration. First, geometry-aware SpS constructs a screened local luminance reference for each location by aggregating spatial neighbors under depth and surface-normal consistency. The one-sided deviation of the observed luminance below this reference measures the degree of spatial surprise. A significant attenuation relative to brighter geometrically compatible support produces a stronger SpS response, whereas spatially homogeneous dark surfaces generally yield weaker responses. Second, since material transitions on the same surface may nevertheless produce similar luminance deviations, GeoSurprise further incorporates semantic cues during restoration, thereby enabling more reliable shadow removal.

\subsection{Spatial Surprise Prior (SpS prior)}
\label{app:sps_details}

\begin{algorithm}[t!]
\caption{Spatial surprise prior estimation}
\label{alg:app_sps}
\begin{algorithmic}[1]
\REQUIRE Shadow image $I_s$; depth estimator $\mathcal D$;
depth-to-normal operator $\mathcal N$; neighborhood radius $m$
\ENSURE Spatial surprise prior $S$

\STATE Construct $\mathcal Q$ and normalized coordinates $\mathbf u$ using
Eqs.~\eqref{eq:app_candidate_neighborhood}--%
\eqref{eq:app_normalized_coordinate}
\STATE Estimate $D_0\leftarrow\mathcal D(I_s)$ and
$N_0\leftarrow\mathcal N(D_0)$
\STATE Compute $\widetilde D$, $\widehat N$, and $L$ using
Eqs.~\eqref{eq:app_depth_standardization},
\eqref{eq:app_normal_orientation}, and
\eqref{eq:app_log_luminance}

\FORALL{$p\in\mathcal P$}
    \STATE Estimate $\mathbf g_N(p)$ using
    Eqs.~\eqref{eq:app_slope_weight}--\eqref{eq:app_slope}
\ENDFOR

\FORALL{$p\in\mathcal P$}
    \FORALL{$q\in\mathcal Q(p)$}
        \STATE Compute the directed residuals $e_D(p,q)$ and $e_N(p,q)$
        using Eq.~\eqref{eq:app_geometry_residuals}
    \ENDFOR
\ENDFOR

\FORALL{$p\in\mathcal P$}
    \STATE Compute $G_D(p)$ and $G_N(p)$ using
    Eqs.~\eqref{eq:app_weighted_average}--%
    \eqref{eq:app_geometry_statistics}
\ENDFOR
\STATE Compute $\sigma_D$ and $\sigma_N$ using
Eq.~\eqref{eq:app_geometry_scales}
\FORALL{$p\in\mathcal P$}
    \STATE Compute $C_g(p)$ using Eq.~\eqref{eq:app_geometry_confidence}
\ENDFOR

\FORALL{$p\in\mathcal P$}
    \FORALL{$q\in\mathcal Q(p)$}
        \STATE Compute $\delta_D(p,q)$, $\delta_N(p,q)$, and $Z_g(p,q)$
        using Eq.~\eqref{eq:app_geometry_screening}
    \ENDFOR
\ENDFOR

\FORALL{$p\in\mathcal P$}
    \STATE Compute $\omega(p,q)_{\{q\in\mathcal Q(p)\}}$ and $W(p)$ using
    Eq.~\eqref{eq:app_reference_weight}
    \IF{$W(p)>0$}
        \STATE Compute $\overline L(p)$ using
        Eq.~\eqref{eq:app_luminance_reference}
        \STATE Compute $R(p)$ using Eq.~\eqref{eq:app_attenuation_residual}
    \ELSE
        \STATE $\overline L(p)\leftarrow L(p)$ and $R(p)\leftarrow0$
    \ENDIF
\ENDFOR

\STATE Compute $\sigma_L$ and $S$ using Eq.~\eqref{eq:app_sps_prior}
\RETURN $S$
\end{algorithmic}
\end{algorithm}

Building on the preceding observation, SpS provides a soft,
geometry-aware measure of neighborhood-relative luminance attenuation.
It neither directly identifies dark pixels nor predicts a binary shadow
mask. Instead, it compares each pixel with a local log-luminance reference
constructed from geometrically compatible neighbors. A large response
requires the center pixel to be darker than this reference and its local
geometry to be reliable, whereas a uniformly dark neighborhood generally
produces a small response. Because material transitions on the same surface
may also induce positive attenuation, SpS is used as a restoration condition
and is complemented by downstream semantic features.

Let $\mathcal P$ denote the image domain. For each pixel $p$, we define a
fixed candidate neighborhood $\mathcal Q$
\begin{equation}
\mathcal Q(p)=
\bigl(\Omega_m(p)\setminus\{p\}\bigr)\cap\mathcal P,
\label{eq:app_candidate_neighborhood}
\end{equation}
where $\Omega_m(p)$ is a local window of radius $m$. The set
$\mathcal Q(p)$ corresponds to the neighborhood $\Omega(p)$ used in the
main paper. It is specified before geometry screening and is reciprocal,
i.e., $q\in\mathcal Q(p)$ if and only if $p\in\mathcal Q(q)$. For an input
of width $W_I$ and height $H_I$, let
\begin{equation}
\begin{aligned}
\mathbf u(p)&=
\left(
\frac{x_p}{\max(W_I-1,1)},
\frac{y_p}{\max(H_I-1,1)}
\right)^\top, \\
\Delta\mathbf u_{pq}&=\mathbf u(q)-\mathbf u(p),
\end{aligned}
\label{eq:app_normalized_coordinate}
\end{equation}
where $(x_p,y_p)$ is the pixel coordinate of $p$. Thus, $\mathbf u(p)$ is
the normalized image coordinate used in the main paper.

Given the raw monocular depth estimate $D_0=\mathcal D(I_s)$, we standardize
it over the current input domain as
\begin{equation}
\begin{aligned}
\mu_d
&=\frac{1}{|\mathcal P|}
\sum_{p\in\mathcal P}D_0(p),\\
s_d^2
&=\frac{1}{|\mathcal P|}
\sum_{p\in\mathcal P}\bigl[D_0(p)-\mu_d\bigr]^2,\\
\widetilde D(p)
&=\frac{D_0(p)-\mu_d}{\max(s_d,\epsilon_d)} .
\end{aligned}
\label{eq:app_depth_standardization}
\end{equation}
Here, $s_d$ is the standard deviation used for depth standardization and is
distinct from the adaptive depth-residual scale $\sigma_D$ defined below.
Given the surface normals estimated from depth $N_0=\mathcal N(D_0)$, we express them
in a common coordinate frame, consistently orient them toward the camera,
and normalize them as
\begin{equation}
\begin{gathered}
\widehat N(p)=
\frac{\eta(p)N_0(p)}
{\max\bigl(\|N_0(p)\|_2,\epsilon_N\bigr)},\\
\eta(p)\in\{-1,1\},
\qquad
\widehat N(p)^\top\mathbf v(p)\geq 0,
\end{gathered}
\label{eq:app_normal_orientation}
\end{equation}
where $\mathbf v(p)$ is the viewing direction from the surface point toward
the camera and $\eta(p)$ selects the consistent orientation.

To account for depth variation over a locally slanted surface, we estimate a
normal-guided local affine depth slope
$\mathbf g_N(p)\approx\nabla_{\mathbf u}\widetilde D(p)$. For each
$r\in\mathcal Q(p)$, its fitting weight is
\begin{equation}
\begin{aligned}
w_N(p,r)
&=
K_g(p,r)
\exp\left(
-\frac{\|\widehat N(p)-\widehat N(r)\|_2^2}
{2\beta_N^2}
\right),\\
K_g(p,r)
&=
\exp\left(
-\frac{\|\Delta\mathbf u_{pr}\|_2^2}
{2\beta_g^2}
\right).
\end{aligned}
\label{eq:app_slope_weight}
\end{equation}
We then fit a $p$-anchored affine depth model:
\begin{equation}
\begin{aligned}
\mathbf g_N(p)
&=\arg\min_{\mathbf g\in\mathbb R^2}
\sum_{r\in\mathcal Q(p)} w_N(p,r)\\
&\times
\left[
\widetilde D(r)-\widetilde D(p)
-\mathbf g^\top\Delta\mathbf u_{pr}
\right]^2
+\lambda_g\|\mathbf g\|_2^2 .
\end{aligned}
\label{eq:app_slope}
\end{equation}
The normals guide only the fitting weights; the slope itself is estimated
from the standardized depth rather than directly converted from the
normals. The ridge term stabilizes rank-deficient fits. If
$\mathcal Q(p)=\varnothing$, Eq.~\eqref{eq:app_slope} yields
$\mathbf g_N(p)=\mathbf 0$. Consequently,
$\mathbf g_N(p)^\top\Delta\mathbf u_{pq}$ represents the depth variation
from $p$ to $q$ explained by the locally fitted surface.

We characterize the remaining geometric variation using a
slope-compensated depth-residual magnitude and a surface-normal residual:
\begin{equation}
\begin{aligned}
e_D(p,q)
&=
\left|
\widetilde D(q)-\widetilde D(p)
-\mathbf g_N(p)^\top\Delta\mathbf u_{pq}
\right|,\\
e_N(p,q)
&=
\|\widehat N(q)-\widehat N(p)\|_2 .
\end{aligned}
\label{eq:app_geometry_residuals}
\end{equation}
Although $e_D(p,q)$ is nonnegative, it remains directional because it uses
the slope fitted at $p$.

For any pairwise quantity $h(p,r)$, we define the spatially weighted local
average
\begin{equation}
\left\langle h(p,r)\right\rangle_{r\in\mathcal Q(p)}
=
\frac{
\sum_{r\in\mathcal Q(p)}K_g(p,r)h(p,r)}
{\sum_{r\in\mathcal Q(p)}K_g(p,r)}.
\label{eq:app_weighted_average}
\end{equation}
when $\mathcal Q(p)\neq\varnothing$. The local residual statistics are
\begin{equation}
\begin{aligned}
G_\xi^2(p)
&=
\left\langle e_\xi^2(p,r)\right\rangle_{r\in\mathcal Q(p)},
\qquad \xi\in\{D,N\},\\
G_\xi(p)&=\sqrt{G_\xi^2(p)}.
\end{aligned}
\label{eq:app_geometry_statistics}
\end{equation}
If $\mathcal Q(p)=\varnothing$, we set
$G_D(p)=G_N(p)=0$. Following the main paper, the residual scales are
estimated adaptively over the current input domain:
\begin{equation}
\sigma_\xi
=
\max\left(
\frac{1}{|\mathcal P|}
\sum_{p\in\mathcal P}G_\xi(p),
\epsilon_g
\right),
\;
\xi\in\{D,N\}.
\label{eq:app_geometry_scales}
\end{equation}
The soft geometry confidence is then
\begin{equation}
C_g(p)=
\begin{cases}
\displaystyle
\exp\left[
-\left(
\frac{G_D^2(p)}{2\sigma_D^2}
+
\frac{G_N^2(p)}{2\sigma_N^2}
\right)
\right],
& \mathcal Q(p)\neq\varnothing,\\[8pt]
0,
& \mathcal Q(p)=\varnothing.
\end{cases}
\label{eq:app_geometry_confidence}
\end{equation}
The slope compensation removes depth variation explained by a locally
slanted surface, while $C_g$ retains locations whose remaining depth and
normal residuals are small relative to the adaptive input-specific scales.

To reduce the center dependence of the directional depth residual, we
symmetrize pairwise depth compatibility using the two directed residuals:
\begin{equation}
\begin{aligned}
\delta_D(p,q)
&=
\frac{e_D(p,q)+e_D(q,p)}{2},\\
\delta_N(p,q)
&=e_N(p,q),\\
Z_g(p,q)
&=
\mathbf 1\!\left\{\delta_D(p,q)\leq\tau_D\right\}
\mathbf 1\!\left\{\delta_N(p,q)\leq\tau_N\right\}.
\end{aligned}
\label{eq:app_geometry_screening}
\end{equation}
Because the candidate neighborhoods are reciprocal,
$e_N(p,q)=e_N(q,p)$, and the depth term averages both directions,
$Z_g(p,q)=Z_g(q,p)$. The mask excludes a pair if either its bidirectional
depth residual or its normal residual exceeds the corresponding threshold.

Subsequently, we represent luminance in the logarithmic domain. For an RGB input
normalized to $[0,1]$, let
\begin{equation}
\begin{aligned}
Y(p)
&=
c_R I_s^R(p)+c_G I_s^G(p)+c_B I_s^B(p),\\
L(p)
&=
\log\bigl(Y(p)+\epsilon_L\bigr),
\end{aligned}
\label{eq:app_log_luminance}
\end{equation}
where $(c_R,c_G,c_B)$ are the fixed luma coefficients. For each candidate
neighbor, we define
\begin{equation}
\begin{aligned}
K(p,q)
&=
\exp\left(
-\frac{\|\Delta\mathbf u_{pq}\|_2^2}
{2\beta_L^2}
\right),\\
\omega(p,q)
&=
K(p,q)Z_g(p,q)C_g(q),\\
W(p)
&=
\sum_{q\in\mathcal Q(p)}\omega(p,q).
\end{aligned}
\label{eq:app_reference_weight}
\end{equation}
The screened local log-luminance reference is
\begin{equation}
\overline L(p)=
\begin{cases}
\displaystyle
\frac{
\sum_{q\in\mathcal Q(p)}
\omega(p,q)L(q)}
{W(p)+\epsilon_W},
& W(p)>0,\\[8pt]
L(p),
& W(p)=0.
\end{cases}
\label{eq:app_luminance_reference}
\end{equation}
The resulting one-sided attenuation residual is
\begin{equation}
R(p)=\bigl[\overline L(p)-L(p)\bigr]_+.
\label{eq:app_attenuation_residual}
\end{equation}
If no valid neighbors remain after geometry screening, then $W(p)=0$ and
$R(p)=0$ by construction. The one-sided residual ignores luminance
increases.

Finally, we compute the adaptive attenuation scale and the SpS prior:
\begin{equation}
\begin{aligned}
\sigma_L
&=
\max\left(
\frac{1}{|\mathcal P|}
\sum_{p\in\mathcal P}R(p),
\epsilon_\sigma
\right),\\
S(p)
&=
C_g(p)
\left[
1-\exp\left(-\frac{R(p)}{\sigma_L}\right)
\right].
\end{aligned}
\label{eq:app_sps_prior}
\end{equation}
The resulting $S$ retains neighborhood-relative luminance attenuation where
the local geometric comparison is reliable. Since same-surface material
transitions may still produce positive residuals, $S$ is used as a soft
restoration prior rather than a definitive shadow prediction, while semantic
cues are incorporated downstream to mitigate erroneous correction of
intrinsically dark regions. Algorithm~\ref{alg:app_sps} summarizes the
computation.

\begin{algorithm}[t]
\caption{Lab-space hierarchical fusion}
\label{alg:app_labhf}
\begin{algorithmic}[1]
\REQUIRE High-resolution shadow image $I_s^H$; restoration procedure
$\mathcal{R}_{\theta}$; pyramid levels $n$;
\ENSURE High-resolution shadow-free image $I_f^H$

\STATE Construct $\{I_s^i\}_{i=0}^{n}$ with $I_s^n=I_s^H$
\STATE $I_r^0 \leftarrow \mathcal{R}_{\theta}(I_s^0)$
\IF{$n=0$}
    \STATE \textbf{return}
    $\operatorname{Resize}(I_r^0,\operatorname{size}(I_s^H))$
\ENDIF

\FOR{$i=1$ to $n$}
    \STATE $Y_i \leftarrow
    \operatorname{Stitch}\!\left(
    \mathcal{R}_{\theta}(\operatorname{Tile}(I_s^i))\right)$
    \STATE $X_i \leftarrow
    \operatorname{Resize}(I_r^{i-1},\operatorname{size}(I_s^i))$
    \STATE Convert $X_i$ and $Y_i$ to Lab space using
    Eq.~\eqref{eq:app_labhf_conversion}
    \STATE Fuse lightness using Eq.~\eqref{eq:app_labhf_lightness}
    \STATE Reconstruct $I_r^i$ using
    Eq.~\eqref{eq:app_labhf_reconstruction}
\ENDFOR

\STATE \textbf{return} $I_r^n$
\end{algorithmic}
\end{algorithm}

\subsection{Lab-Space Hierarchical Fusion (Lab-HF)}
\label{app:lab_hf}

Large-format LARS images frequently exceed the practical input size of restoration models. Restoring a downsampled full-scene image provides a spatially coherent reference for global illumination and chromaticity but weakens fine spatial structures. In contrast, tile-wise restoration at finer resolutions retains local structures but may introduce lightness and color inconsistencies across tile boundaries. Lab-HF combines these complementary outputs through coarse-to-fine reconstruction, using the downsampled full-scene result as the initial global reference and the tiled results to recover fine-scale lightness structures.

Let $I_s^0$ denote the downsampled full-scene input compatible with the restoration model. For $n\geq1$, let $\{I_s^i\}_{i=1}^{n}$ denote the local refinement levels in increasing resolution, with $I_s^n=I_s^H$. Here, $n$ counts only the local refinement levels, while $I_s^0$ serves as an additional global base level. We use $\mathcal R_\theta$ to denote the complete inference procedure based on the trained diffusion model $f_\theta$, rather than a single forward evaluation of $f_\theta$. The global base result is obtained as $I_r^0=\mathcal R_\theta(I_s^0)$. At each refinement level $i$, the local tiles of $I_s^i$ are restored using $\mathcal R_\theta$ and stitched to form $Y_i$, while the preceding fused result is resized to current resolution as $X_i=\operatorname{Resize}(I_r^{i-1},\operatorname{size}(I_s^i))$.

The two results are converted to Lab space as
\begin{equation}
\begin{aligned}
(\ell_i^g,a_i^g,b_i^g)
&=\operatorname{RGB2Lab}(X_i),\\
(\ell_i^y,a_i^y,b_i^y)
&=\operatorname{RGB2Lab}(Y_i).
\end{aligned}
\label{eq:app_labhf_conversion}
\end{equation}
Their lightness components are fused by
\begin{equation}
\ell_i^f=
\mathcal G_k(\ell_i^g)
+\ell_i^y-\mathcal G_k(\ell_i^y),
\label{eq:app_labhf_lightness}
\end{equation}
where $\mathcal G_k$ denotes a Gaussian low-pass operator with kernel parameter $k$. Specifically, $\mathcal G_k(\ell_i^g)$ propagates the low-frequency lightness of the preceding fused reference, whereas $\ell_i^y-\mathcal G_k(\ell_i^y)$ introduces the high-frequency lightness structure recovered by tiled restoration. The fused image is reconstructed using the chromaticity of the propagated reference:
\begin{equation}
I_r^i=
\operatorname{Lab2RGB}(\ell_i^f,a_i^g,b_i^g).
\label{eq:app_labhf_reconstruction}
\end{equation}
The reconstruction is progressively refined until the original resolution is reached. For $n\geq1$, the final result is $I_f^H=I_r^n$. When $n=0$, no local refinement or Lab-space fusion is performed, and the global base result is directly resized to the original image resolution. Algorithm~\ref{alg:app_labhf} summarizes the procedure.

% ============================================================================
\section{Extended Ablation Studies}
\label{app:ablations}

\begin{table}[t]
\centering
\begin{tabular*}{\linewidth}{@{\extracolsep{\fill}}@{}cccccc@{}}
\toprule
$S$ & $F$ & $\mathcal{L}_{mask}$ & PSNR $\uparrow$ & SSIM $\uparrow$ & RMSE $\downarrow$ \\
\midrule
& & & 22.71 & 0.865 & 8.59 \\
\ding{51} & & & 23.12 & 0.867 & 8.42 \\
\ding{51} & \ding{51} & & 23.87 & 0.871 & 7.68 \\
\ding{51} & & \ding{51} & 23.32 & 0.865 & 8.19 \\
\ding{51} & \ding{51} & \ding{51} & \textbf{24.19} & \textbf{0.878} & \textbf{7.57} \\
\bottomrule
\end{tabular*}
\caption{Ablation of SpS-CD components on \ks-P. $S$, $F$, and $\mathcal{L}_{mask}$ denote the SpS prior, semantic cues and auxiliary mask supervision, respectively.}
\label{tab:sps_components}
\end{table}

\begin{table}[t]
\centering
    \begin{tabular*}{\linewidth}{@{\extracolsep{\fill}}lccc@{}}
    \toprule
    Model & PSNR $\uparrow$ & SSIM $\uparrow$ & RMSE $\downarrow$ \\
    \midrule
    VGGT & 24.90 & \textbf{0.901} & 7.45 \\
    Depth Pro & \textbf{24.95} & 0.900 & 7.43 \\
    Depth Anything 1 & 24.91 & 0.900 & 7.42 \\
    Depth Anything 2 & 24.94 & 0.899 & 7.42 \\
    Depth Anything 3 (default) & 24.94 & 0.900 & \textbf{7.40} \\
    \bottomrule
    \end{tabular*}
    \caption{Ablation of monocular depth backbones on UAV-SC.}
    \label{tab:app_depth_backbone}
\end{table}

To further validate the effectiveness of individual components in GeoSurprise, this section presents additional ablation studies. We adopt the same evaluation metrics as in the main experiments, including PSNR, SSIM, and RMSE. Higher PSNR and SSIM values, together with a lower RMSE, indicate better restoration performance. For fair comparison, all ablation experiments follow the same training and evaluation protocols, including the computational platform, data splits, optimization settings, and hyperparameters, unless otherwise specified. 

\subsection{Ablation of SpS-CD Components}

Table~\ref{tab:sps_components} evaluates the contributions of the
SpS prior, semantic cues and the auxiliary mask branch in Spatial Surprise Conditional Diffusion (SpS-CD). Introducing the SpS prior improves PSNR by 0.41~dB and reduces RMSE by 1.98\% over the diffusion baseline, showing that neighborhood-relative attenuation provides useful spatial guidance for restoration. Adding semantic cues to SpS further improves PSNR from 23.12 to 23.87 dB and reduces RMSE to 7.68, consistent with semantic context helping suppress material-induced restoration errors across heterogeneous urban surfaces. The auxiliary mask branch provides an additional PSNR gain of 0.20 dB over SpS and reduces RMSE to 8.19, indicating that explicit shadow-region supervision benefits restoration localization. Combining all components achieves the best overall performance, improving PSNR by 1.48~dB and reducing RMSE by approximately 11.87\% relative to the
baseline, confirming the complementary roles of spatial surprise, shadow awareness, and semantic context in SpS-CD for LARS shadow removal.

\begin{figure*}[t]
\centering
\includegraphics[width=1.0\textwidth]{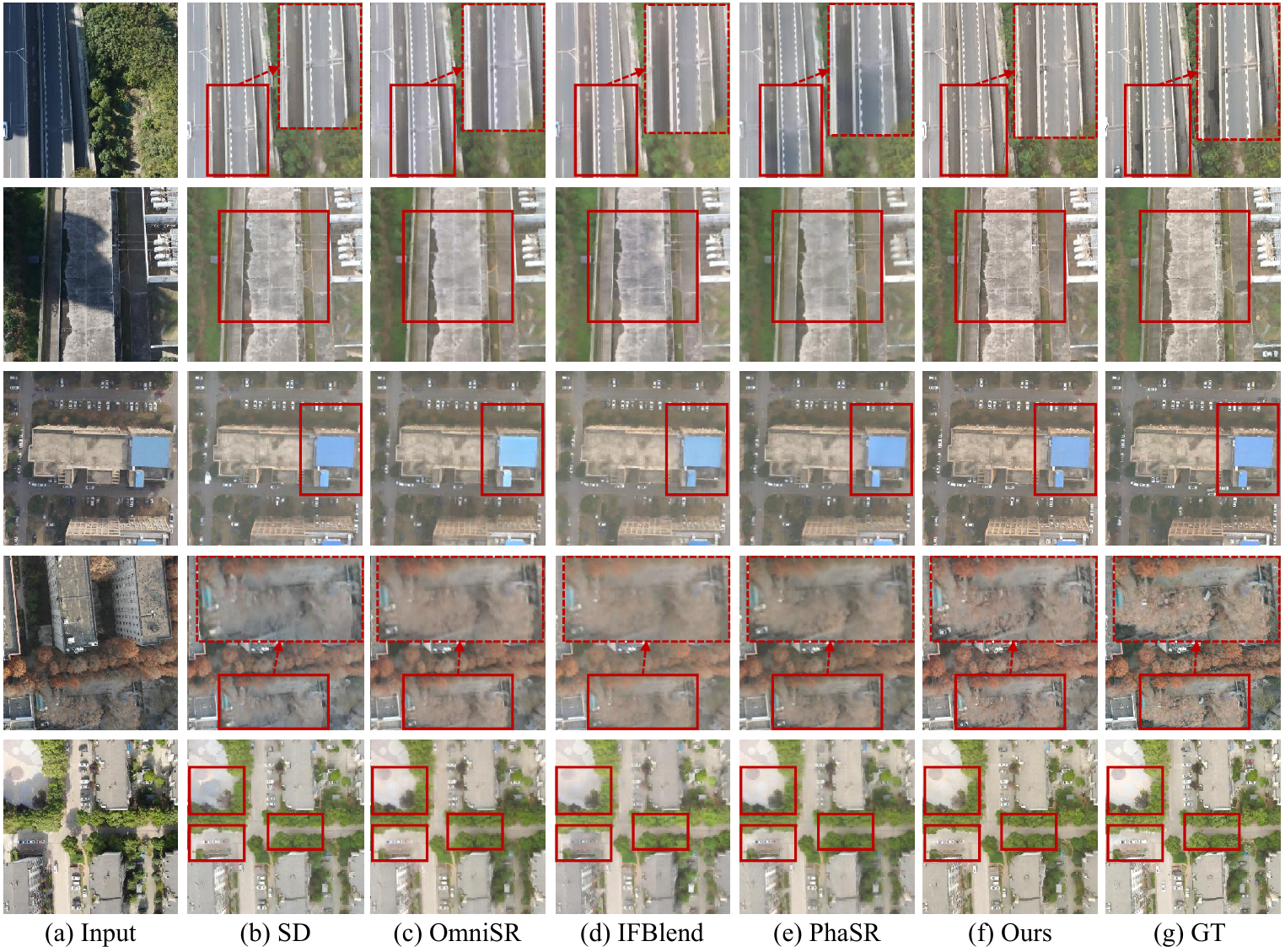}
\caption{{Additional visualization of UAV-SC.} Compared with ShadowDiffusion (\emph{SD})~\cite{guo2023shadowdiffusion}, \emph{OmniSR}~\cite{xu2025omnisr}, \emph{IFBlend}~\cite{vasluianu2024ifblend}, and \emph{PhaSR}~\cite{lee2026phasr}, \method removes cast shadows more completely while preserving surface colors and structural details in the red-boxed regions.}
\label{fig:uavsc-app}
\end{figure*}

\begin{figure*}[t]
\centering
\includegraphics[width=1.0\textwidth]{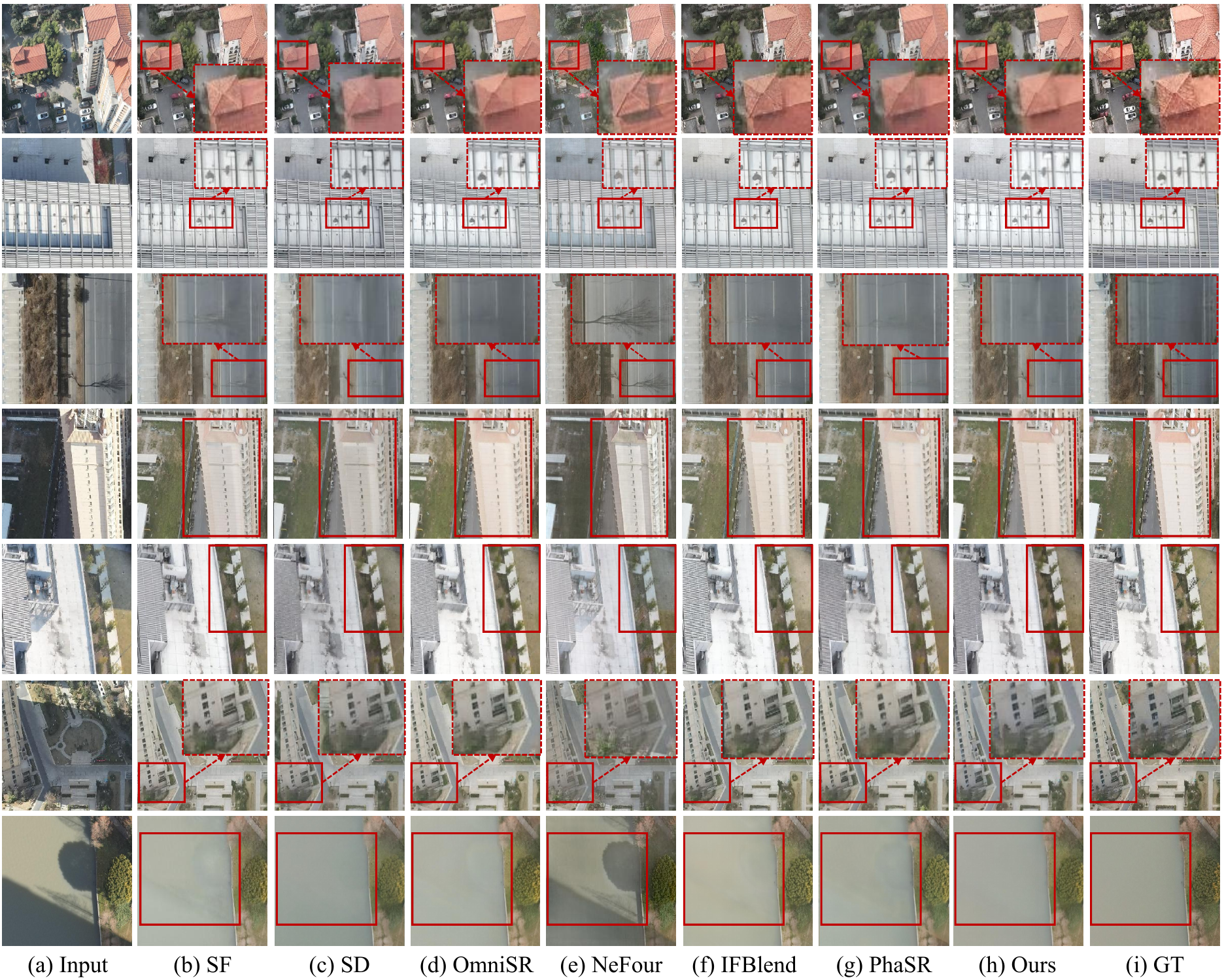}
\caption{{Additional visualization of CCSR-P.} Compared with ShadowFormer (\emph{SF})~\cite{guo2023shadowformer}, ShadowDiffusion (\emph{SD}), \emph{OmniSR}, \emph{NeFour}~\cite{chi2024nefour}, \emph{IFBlend}, and \emph{PhaSR}, \method achieves more complete and visually coherent shadow removal while better preserving structural details, surface appearance, and natural illumination in the red-boxed regions.}
\label{fig:app-ks-visualization}
\end{figure*}

\begin{figure*}[t]
\centering
\includegraphics[width=1.0\textwidth]{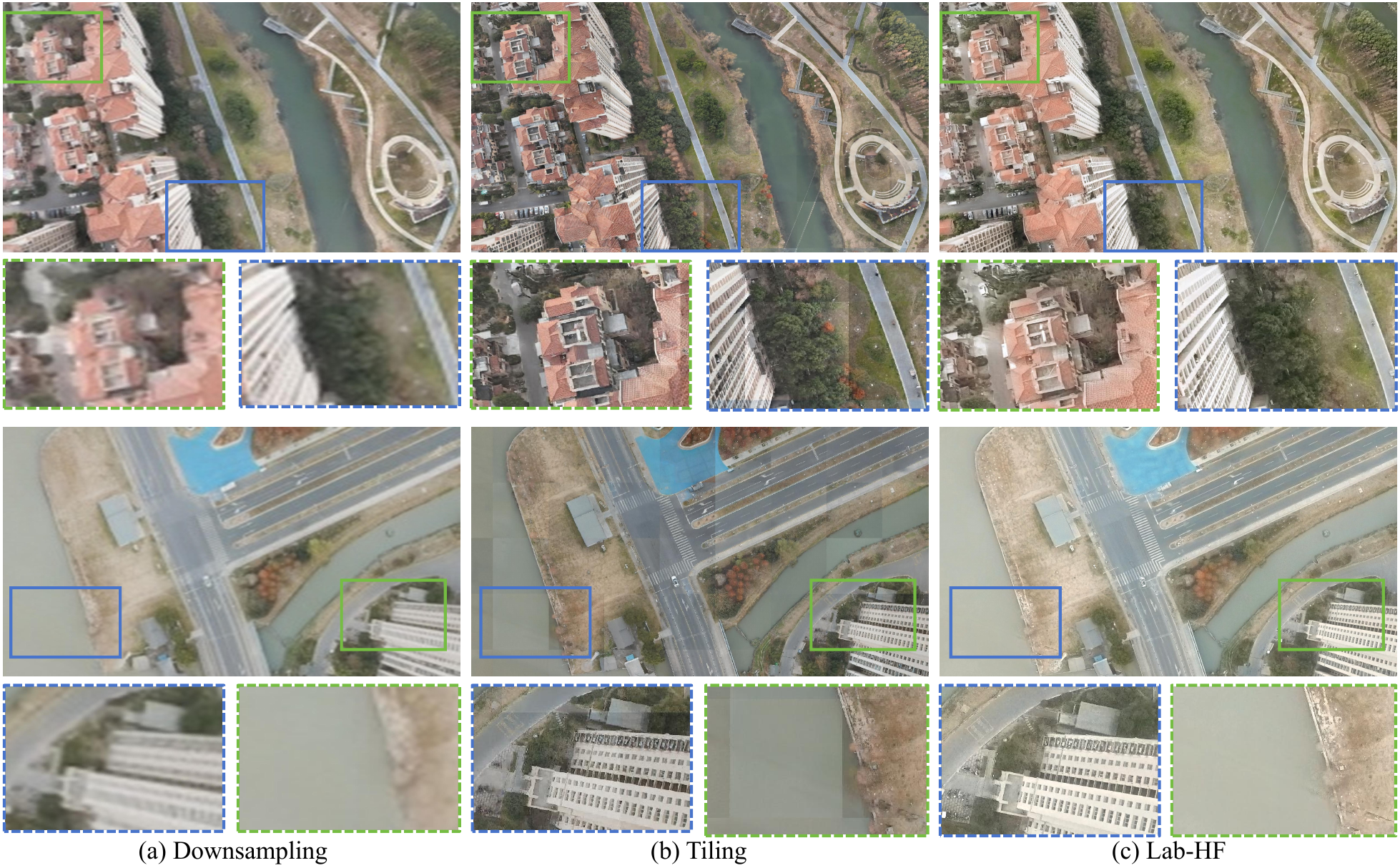}
\caption{{Additional visualization of high-resolution inference strategies on \ks-H.} Compared with downsampling and tiling, Lab-HF better preserves fine structures while avoiding inter-tile illumination discontinuities in the boxed regions.}
\label{fig:app_largeformat_comparison}
\end{figure*}

\subsection{Ablation of Monocular Depth Backbone}
\label{app:ablation_depth_backbone}

Table~\ref{tab:app_depth_backbone} compares five pretrained monocular geometry backbones, including VGGT~\cite{wang2025vggt}, Depth Pro~\cite{bochkovskiy2025depthpro}, Depth Anything 1, 2, and 3~\cite{yang2024depthanything1, yang2024depthanything2, lin2025depthanything3}. The resulting performance varies by only 0.05 dB in PSNR, 0.002 in SSIM, and 0.05 in RMSE. This limited sensitivity is consistent with the role of monocular geometry in GeoSurprise: depth and surface normals are used to identify locally comparable surface neighborhoods rather than to reconstruct metrically accurate geometry. Depth standardization, slope compensation, and input-adaptive residual scaling further reduce sensitivity to backbone-specific scale and local estimation errors. We adopt Depth Anything 3~\cite{lin2025depthanything3} as the default because it achieves the lowest RMSE and balanced overall performance.

\begin{table}[t]
\centering

\setlength{\tabcolsep}{6pt}
    \begin{tabular*}{\linewidth}{@{\extracolsep{\fill}}lccc@{}}
    \toprule
    Perturbation & PSNR $\uparrow$ & SSIM $\uparrow$ & RMSE $\downarrow$ \\
    \midrule
    Gaussian & 24.91 & 0.898 & 7.43 \\
    Salt-and-pepper & 24.92 & 0.898 & 7.43 \\
    Speckle & 24.87 & 0.897 & 7.45 \\
    Dropout & 24.89 & 0.898 & 7.44 \\
    Patch corruption & 24.67 & \textbf{0.901} & 7.69 \\
    None (complete model) & \textbf{24.94} & 0.900 & \textbf{7.40} \\
    \bottomrule
    \end{tabular*}
    \caption{Ablation of depth perturbation on UAV-SC.}
    \label{tab:app_depth_noise}
\end{table}

\subsection{Ablation of Depth Perturbation}
\label{app:ablation_noise}

To investigate the sensitivity of SpS to imperfect geometric cues, we perturb the normalized depth features before SpS prior estimation using Gaussian noise, salt-and-pepper noise, speckle noise, dropout, and contiguous patch corruption. As shown in Table~\ref{tab:app_depth_noise}, pointwise or sparsely distributed perturbations cause only minor performance changes, which is consistent with the use of local aggregation and input-adaptive geometric residual scales. In contrast, contiguous patch corruption causes a more noticeable performance degradation, decreasing PSNR by 0.27~dB and increasing RMSE by 0.29. Such spatially coherent corruption disrupts the geometric continuity of an entire neighborhood and therefore affects the selection of geometrically compatible luminance references. Overall, these results suggest that SpS is relatively insensitive to moderate isolated depth errors but is more affected by contiguous regions in which local geometric structure is missing or distorted.

\subsection{Ablation of Cue Integration Designs for SpS}

\label{app:ablation_fusion}

\begin{table}[t]
\centering
    \begin{tabular*}{\linewidth}{@{\extracolsep{\fill}}lccc@{}}
    \toprule
    Integration design & PSNR $\uparrow$ & SSIM $\uparrow$ & RMSE $\downarrow$ \\
    \midrule
    Concat-Conv & 24.12 & 0.883 & 8.98 \\
    Weighted-Sum & 24.21 & 0.880 & 8.03 \\
    MLP-Fusion & 24.72 & 0.878 & 7.79 \\
    Sum-Conv & 24.32 & 0.879 & 7.88 \\
    Structured SpS (ours) & \textbf{24.94} & \textbf{0.900} & \textbf{7.40} \\
    \bottomrule
    \end{tabular*}
    \caption{Ablation of cue integration designs for SpS construction on UAV-SC.}
    \label{tab:app_cue_fusion}
\end{table}

Table~\ref{tab:app_cue_fusion} compares the proposed structured SpS formulation with generic cue-fusion designs while keeping the remaining restoration framework unchanged. The baselines cover several common
integration mechanisms. Weighted-Sum combines luminance, depth, and normal
cues through a linear combination. Sum-Conv first aggregates the cues by
element-wise summation and then applies convolutional refinement, whereas Concat-Conv preserves their individual channels before convolutional mixing. MLP-Fusion further models nonlinear interactions among the heterogeneous cues. Despite their increasing representational capacity, these generic operators
treat the three cues as homogeneous inputs and do not explicitly encode their distinct roles in shadow reasoning. In contrast, the proposed SpS formulation uses depth and normal cues to determine whether neighboring pixels are geometrically comparable, and then measures the one-sided luminance attenuation within the resulting geometry-consistent neighborhood. This structured integration consistently outperforms all generic baselines, improving PSNR by 0.22~dB and SSIM by 0.017, while reducing RMSE by 5.00\% compared with the best generic baseline for each metric. These results indicate that the improvement arises not merely from increasing fusion capacity, but from explicitly assigning geometry and luminance cues their appropriate roles in SpS estimation.

\begin{table}[t]
    \centering

    \setlength{\tabcolsep}{7pt}
    \begin{tabular}{lccc}
        \toprule
        Pyramid levels $n$ & PSNR $\uparrow$ & SSIM $\uparrow$ & RMSE $\downarrow$ \\
        \midrule
        $n=0$ (global only) & 18.68 & 0.493 & 13.53 \\
        $n=1$               & 21.19 & 0.703 & 10.88 \\
        $n=2$               & 21.54 & 0.709 & 10.61 \\
        $n=3$ (default)     & \textbf{21.77} & \textbf{0.740} & \textbf{10.39} \\
        $n=4$               & {21.72} & {0.723} & {10.47} \\
        \bottomrule
    \end{tabular}
    \caption{{Ablation of the number of local pyramid levels in Lab-HF on the \ks-H test set.} $n=0$ denotes global-only restoration without hierarchical local refinement.}
    \label{tab:pyramid_levels}
\end{table}

\subsection{Ablation of Number of Local Pyramid Levels}

Table~\ref{tab:pyramid_levels} investigates the effect of the number of pyramid levels $n$ in Lab-HF on the \ks-H test set. When $n=0$, only the coarse global restoration is retained without hierarchical local refinement, resulting in limited
detail recovery. This is different from the downsampling inference strategy, which additionally employs super-resolution reconstruction. Introducing one local pyramid level substantially improves PSNR and SSIM by 2.51~dB and 0.210, respectively, while reducing RMSE by 19.59\%, demonstrating the importance of combining global illumination reference with local restoration. Increasing $n$ from 1 to 3 further yields consistent improvements, as progressively finer local predictions provide complementary structural details while the global reference maintains illumination coherence. However, further increasing the number of levels to $n=4$ leads to a slight performance decrease, suggesting that excessive refinement may introduce redundant fine-scale processing and accumulated fusion errors. We therefore adopt $n=3$ as the default setting in all experiments.

\subsection{Ablation of Semantic Encoder Backbone}

\begin{table}[t]
    \centering
    \setlength{\tabcolsep}{2pt}
    \begin{tabular}{lccc}
        \toprule
        Semantic Backbone & PSNR $\uparrow$ & SSIM $\uparrow$ & RMSE $\downarrow$ \\
        \midrule
        DINOv1~\cite{caron2021emerging} & 24.75 & 0.893 & 7.65 \\
        DINOv2~\cite{oquab2023dinov2}   & 24.66 & 0.889 & 7.72 \\
        DINOv3~\cite{meta2025dinov3}    & \textbf{24.94} & \textbf{0.900} & \textbf{7.40} \\
        \bottomrule
    \end{tabular}
    \caption{Ablation of frozen semantic encoder backbones on UAV-SC.}
    \label{tab:s_dino}
\end{table}

Table~\ref{tab:s_dino} compares three frozen representative DINO variants, including DINOv1~\cite{caron2021emerging}, DINOv2~\cite{oquab2023dinov2}, and DINOv3~\cite{meta2025dinov3}, which serves as the semantic feature extractor in SpS-CD on UAV-SC. All other settings are keeping fixed. Across the three backbones, restoration performance varies within a narrow range of $0.28$~dB in PSNR, $0.011$ in SSIM, and $0.32$ in RMSE, indicating limited sensitivity to the specific semantic encoder choice. This stability aligns with the complementary design of SpS-CD, where the geometry-constrained SpS prior provides primary spatial guidance for shadow localization while semantic features serve as high-level contextual support. Among the evaluated backbones, DINOv3 achieves the best performance across all three metrics, supporting its adoption as the default semantic encoder.

\begin{table}[t]
    \centering
    \setlength{\tabcolsep}{7.5pt}
    \begin{tabular}{lccc}
        \toprule
        Method & PSNR $\uparrow$ & SSIM $\uparrow$ & RMSE $\downarrow$ \\
        \midrule
        ShadowDiffusion & 20.40 & 0.747 & 12.09 \\
        GeoSurprise (Ours)  & \textbf{21.47} & \textbf{0.788} & \textbf{11.26} \\
        \bottomrule
    \end{tabular}
    \caption{Zero-shot cross-dataset generalization trained on UAV-SC and evaluated directly on CCSR-P.}
    \label{tab:s_gen}
\end{table}

\subsection{Zero-Shot Cross-Dataset Generalization}

To assess out-of-domain transferability, we evaluate models trained solely on UAV-SC directly on CCSR-P without any fine-tuning. As shown in Table~\ref{tab:s_gen}, GeoSurprise consistently outperforms the ShadowDiffusion baseline by $1.07$~dB in PSNR and $0.041$ in SSIM while reducing RMSE by $6.87\%$. These gains indicate the stronger cross-dataset generalization capability of our proposed SpS-guided framework.

% ============================================================================
\section{Additional Visual Comparisons}
\label{app:visualizations}

This section presents additional visual comparisons with ShadowFormer~\citep{guo2023shadowformer}, ShadowDiffusion~\citep{guo2023shadowdiffusion}, IFBlend~\citep{vasluianu2024ifblend}, NeFour~\citep{chi2024nefour}, OmniSR~\citep{xu2025omnisr}, and PhaSR~\citep{lee2026phasr} on UAV-SC and CCSR. The results further demonstrate the practical effectiveness of \method in achieving robust shadow removal across diverse LARS scenes at both patch and high-resolution levels.

\subsection{Additional Visual Comparisons on UAV-SC}
\label{app:sps_visualization}

As shown in Fig.~\ref{fig:uavsc-app}, \method achieves more complete shadow removal across diverse surfaces, including roads, rooftops, bare ground, and vegetation. Competing methods often retain residual shadows, introduce local over-brightening or color shifts, or blur structural details such as lane markings and roof boundaries. In contrast, \method produces illumination closer to the shadow-free references while maintaining clearer structures and smoother transitions around shadow boundaries, demonstrating robust restoration across diverse LARS scenes.

\subsection{Additional Visual Comparisons on \ks-P}
\label{app:patch_visualization}

As shown in Fig.~\ref{fig:app-ks-visualization}, the competing methods exhibit several typical failure cases on \ks-P. In large smooth regions such as water bodies, some methods leave noticeable shadow residuals or produce uneven brightness transitions, indicating insufficient correction of shadow attenuation. In scenes containing rooftops, roads, and building facades, several methods introduce over-enhancement, color deviation, or blurred textures, causing the restored regions to deviate from the shadow-free references. By contrast, \method removes shadows more thoroughly across diverse surface types, while maintaining more stable colors and natural local textures. These results demonstrate that \method better handles both large-area illumination correction and fine-structure preservation in complex urban LARS scenes.

\subsection{Additional Visual Comparisons on \ks-H}
\label{app:largeformat_visualization}

Figure~\ref{fig:app_largeformat_comparison} compares the three high-resolution inference strategies on large-format LARS scenes. Downsampling-based inference causes substantial detail loss, blurring dense rooftop layouts, building boundaries, and road structures. Tiling preserves more local details but introduces visible illumination discontinuities across independently restored regions, particularly on smooth water surfaces and large homogeneous areas. In contrast, Lab-HF retains clearer structural details and produces more spatially coherent restoration without noticeable seams, demonstrating its advantage in balancing local fidelity and whole-image consistency for high-resolution LARS imagery.

\subsection{Additional Visual Analysis of SpS Features}

\begin{figure}[t]
    \centering
    \includegraphics[width=\linewidth]{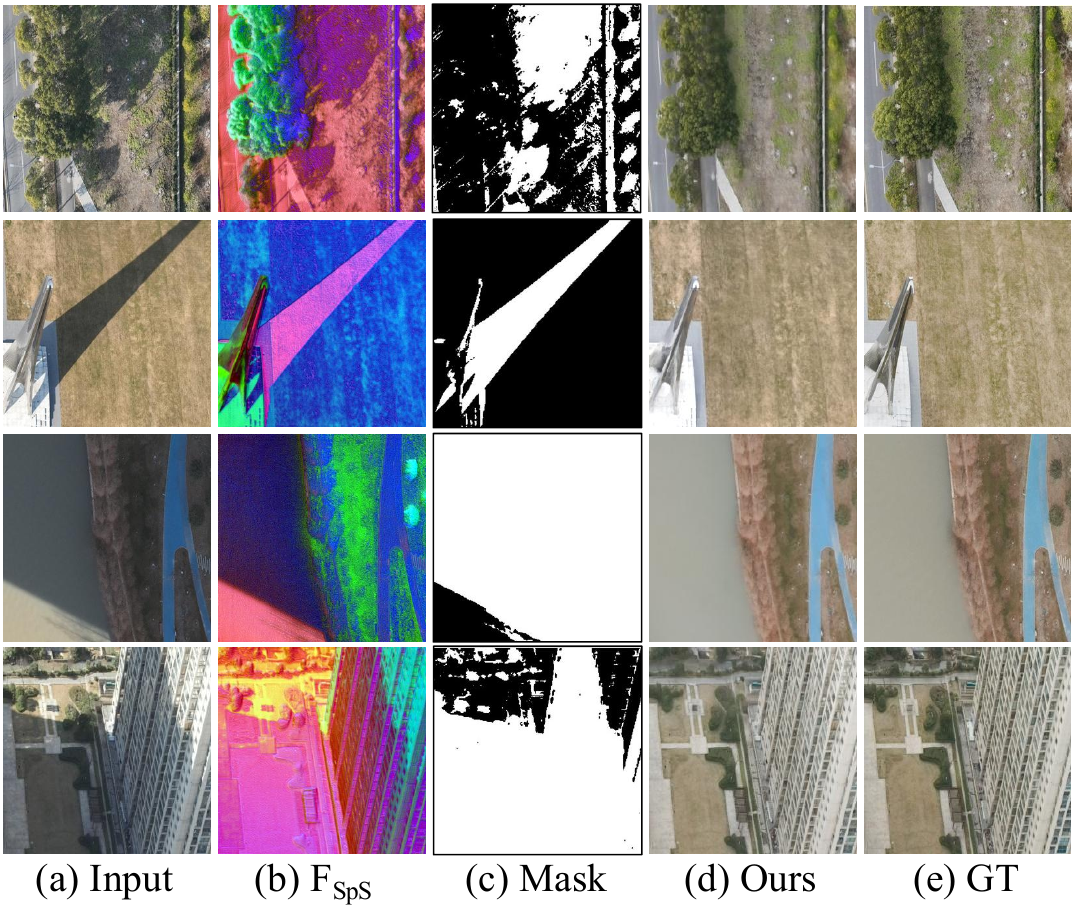}
    \caption{{Visualization of SpS features, auxiliary shadow masks, and restoration results.} $F_{\mathrm{SpS}}$ visualizes SpS feature via PCA, with similar colors denoting similar patterns.}
    \label{fig:sps_relation}
\end{figure}

Figure~\ref{fig:sps_relation} visualizes the SpS feature $F_{\mathrm{SpS}}$, the auxiliary predicted shadow mask, and the final restored result. In the PCA visualization of $F_{\mathrm{SpS}}$, where closer colors indicate more similar local patterns, shadowed and sunlit areas on geometrically consistent surfaces exhibit clear feature contrast with sharp boundary transitions, such as the elongated shadow on the grass in the second row and the building shadow across the courtyard in the fourth row. Meanwhile, distinct geometric structures and intrinsically dark regions, including the tree canopy in the first row and the vertical structure in the second row, remain well separated rather than being confused with cast shadows. Supported by this geometry-aware discrimination, the auxiliary predicted masks in Fig.~\ref{fig:sps_relation}(c) accurately localize both sharp and large-scale shadows across diverse materials while avoiding false activation on sunlit or intrinsically dark surfaces. As a result, \method performs focused shadow removal without boundary artifacts while preserving natural surface appearance and fine textures, closely matching the ground truth.

\end{document}